\documentclass[10pt,twocolumn,letterpaper]{article}

\usepackage[pagenumbers]{cvpr} 

\usepackage{colortbl}

\usepackage{pifont}
\newcommand{\cmark}{\ding{51}}
\newcommand{\xmark}{\textcolor{gray}{\ding{55}}}
\newcommand{\na}{\textcolor{gray}{--}}
\definecolor{oursbg}{RGB}{214,228,248}

\usepackage{microtype}

\renewcommand{\paragraph}[1]{\vspace{.5em}\noindent\textbf{#1.}}

\definecolor{cvprblue}{rgb}{0.21,0.49,0.74}
\usepackage[pagebackref,breaklinks,colorlinks,allcolors=cvprblue]{hyperref}

\def\confName{CVPR}
\def\confYear{2027}

\newcommand{\fiction}{\textsc{FIction}}
\newcommand{\method}{ForeSITe}

\def\w{{\mathbf{w}}}

\title{ForeSITe: Forecasting Spatial Interactions with Time}

\author{
Laura Bragagnolo$^{1}$ \quad
Olga Zatsarynna$^{2,3}$ \quad
Lars Doorenbos$^{2,3}$ \quad
Stefano Ghidoni$^{1}$ \quad
Juergen Gall$^{2,3}$\\[4pt]
\normalsize{
$^{1}$University of Padua
$^{2}$University of Bonn
$^{3}$Lamarr Institute for Machine Learning and Artificial Intelligence
}
}

\begin{document}

\twocolumn[{%
\renewcommand\twocolumn[1][]{#1}%
\maketitle
\begin{center}
    \centering \captionsetup{type=figure} 
    \includegraphics[width=0.93\textwidth]{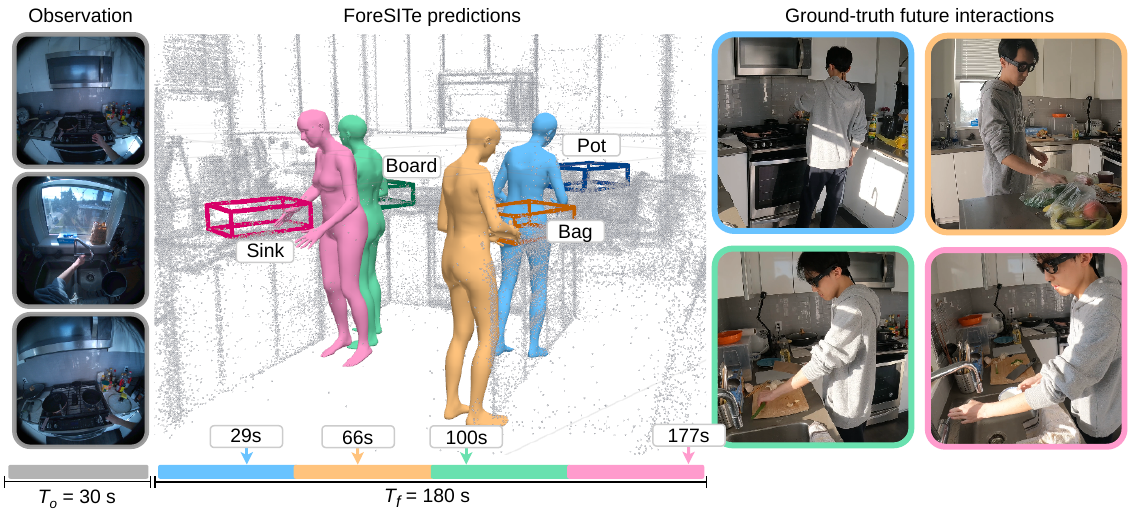} 
    \captionof{figure}{{\textbf{Forecasting Spatial Interactions with Time.}
    \method~forecasts interaction locations and corresponding interaction poses 
    across future time intervals.
    We show one predicted interaction for each interval, with colors indicating temporal order (blue, orange, green, and pink, from earliest to latest). 
    The corresponding ground-truth video frames are shown on the right.}}
    \label{fig:temporal-interaction}
\end{center}%
}]

\begin{abstract}
Anticipating how a person will interact with objects in their environment is an important capability for many assistive AI systems. 
This challenging problem requires reasoning not only about where and how interactions will occur, but also when they will unfold over time.
However, existing approaches predict future interactions without explicitly distinguishing between different stages of an activity
and optimize interaction localization and body pose prediction separately, despite their strong correlation.
To address these limitations, we propose \method~(Forecasting Spatial Interactions with Time), a unified framework for temporally-grounded future interaction forecasting.
\method~introduces a temporal formulation that predicts interactions across discrete future time intervals, capturing how interactions evolve throughout an activity.
It also jointly optimizes interaction localization and body pose prediction to exploit their complementary information.  
Experiments on the future interaction prediction benchmark demonstrate consistent improvements in both tasks across three diverse scenarios.
On the most challenging scenario, Bike Repair, \method~achieves relative gains of 56\% in PR-AUC and 24\% in MPJPE over the next-best method.
We will release our code upon acceptance.
\end{abstract}    
\section{Introduction}


Understanding how people will interact with their environment is a fundamental capability for assistive AI systems~\cite{yang2025egolife, zhang2025proactive, mokhtar2026trafa}, embodied agents~\cite{Ziliotto_2025_CVPR}, and collaborative robots~\cite{koppula2015anticipating, li2022egocentric}. Anticipating future interactions enables these systems to reason about human intent, support task execution, and plan safe and effective actions in shared environments~\cite{valls2023hoi4abot}. Achieving this goal requires reasoning jointly about where interactions will occur in the scene, how the person will interact with the environment, and when these interactions will occur as an activity progresses.

\fiction~\cite{Ashutosh_2025_CVPR} introduced future interaction prediction by forecasting interaction locations and corresponding body poses;
however, these interactions are predicted over a fixed time horizon as an unordered set, without explicitly modeling when they occur.
As a result, interactions occurring at different stages of an activity are collapsed into a single prediction, failing to capture how future interactions depend on one another and unfold over time.
For example, after reaching for a knife, a person is more likely to interact with a cutting board than with a refrigerator.
Moreover, existing approaches optimize interaction localization and body pose prediction separately, despite their strong interconnection:
the type of object being interacted with and its spatial location influence the person's body pose, and vice versa.
In this work, we address these shortcomings by proposing \method, a unified framework for temporally-grounded future interaction forecasting.
\method~forecasts interaction locations and corresponding body poses across future time intervals, as illustrated in Figure~\ref{fig:temporal-interaction}.

To this end, we introduce a temporal formulation that divides the prediction horizon into discrete time intervals and predicts interactions within each window.
To enable coherent predictions over time, we propose to condition each future prediction on both the encoded scene context and the history of observed interactions, allowing the model to propagate temporal cues from the past into future interaction forecasts. 
We design \method~as a joint learning framework for interaction location and body pose prediction, where a diffusion-based pose decoder is conditioned on the predicted interaction locations and both tasks are optimized jointly, 
allowing them to benefit one another. 
Additionally, the diffusion formulation enables capturing the inherent multi-modality of future human poses.
 
We evaluate our approach on the future interaction prediction benchmark~\cite{Ashutosh_2025_CVPR} across its three domains: Cooking, Bike Repair, and Health. Our experiments demonstrate that \method~consistently outperforms prior work in both interaction localization and body pose prediction through explicit temporal modeling and joint optimization. 
On Bike Repair, the most challenging scenario, \method~achieves relative improvements of 56\% in PR-AUC and 24\% in MPJPE over the best baseline.
Overall, our contributions can be summarized as follows:
\begin{enumerate}
\item We introduce a novel formulation for temporally-grounded future interaction forecasting that predicts interactions across future time intervals.
\item We propose \method, a unified framework that jointly optimizes interaction location and body pose prediction, exploiting their complementary information.
\item We show consistent improvements in both tasks over previous methods across three activity domains.
\end{enumerate}

\section{Related Work}

\paragraph{Future Interaction Forecasting}
Anticipating human behavior from egocentric video has been studied through action anticipation~\cite{abu2018will,furnari2019would,girdhar2021anticipative,gong2022future,ashutosh2023hiervl,zatsarynna2025manta}, next-active-object prediction~\cite{grauman2022ego4d,thakur2024leveraging, thakur2024anticipating}, and interaction-hotspot forecasting~\cite{liu2020forecasting,liu2022joint}.
These methods predict action labels, active objects, or image-space contacts rather than 3D interactions.
Other works predict 3D hand targets~\cite{li2022egocentric,fang2024egopat3dv2} or short-term trajectories~\cite{bao2023uncertainty,ma2025novel,hatano2025invisible}, without forecasting longer-horizon interactions and full-body poses.
Ryan~et~al.~\cite{ryan2026forecasting} forecast 3D scanpaths rather than hand-object interactions.
\fiction~\cite{Ashutosh_2025_CVPR} introduced 4D future interaction prediction, forecasting 3D interaction locations and corresponding body poses from egocentric observations and a voxelized 3D scene representation.
More recently, Chu~et~al.~\cite{chu2026continuous} proposed forecasting the next $K$ interactions as a sequence of 3D hand locations and body poses.
However, they predict a fixed number of interactions and do not model when they occur.
In contrast, building on \fiction, we forecast interactions across ordered future time intervals over a multi-minute horizon, explicitly grounding future interactions in time.
We further show in the supplementary that \method~transfers to the formulation of~\cite{chu2026continuous} with minor adaptations, outperforming their method in interaction localization.

\paragraph{Human-Object Interaction Generation}
Prior work on human-object interaction focuses on generating human poses satisfying object-contact and scene constraints~\cite{hassan2021populating,li2024genzi}, synthesizing human-object motion~\cite{xu2023interdiff,diller2024cg,peng2025hoi}, or forecasting short-term motion toward goals or contacts~\cite{cao2020long,mao2022contact}.
These methods either assume known interaction targets or focus on short prediction horizons.
In contrast, we forecast future interaction locations from egocentric observations and jointly learn to generate corresponding full-body poses conditioned on these locations.

\paragraph{Diffusion Models for Human Pose and Motion}
Diffusion models have been successfully applied to text-conditioned motion generation~\cite{zhang2024motiondiffuse,tevet2023human}, motion completion and prediction~\cite{chen2023humanmac}, and scene-aware interaction synthesis~\cite{xu2023interdiff,diller2024cg}. 
While these methods typically generate motion sequences, we learn the distribution of full-body poses at anticipated interaction moments.
\section{Method}

\begin{figure*}[t]
  \centering
  \includegraphics[width=\textwidth]{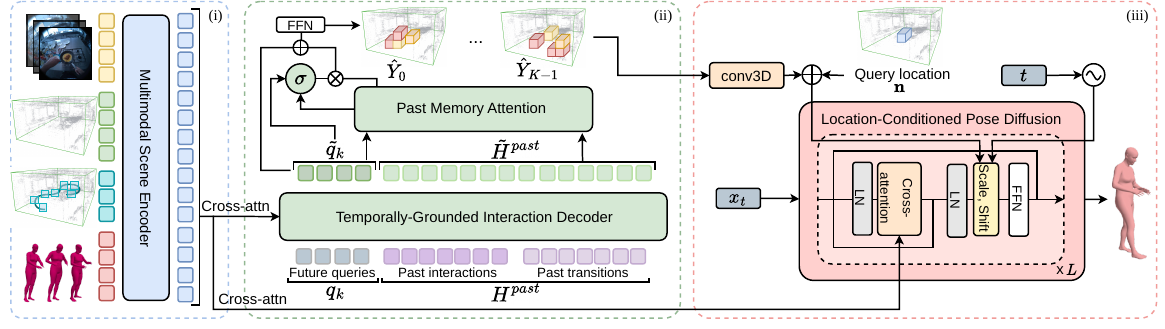}
  \caption{\textbf{Overview of \method.} The Multimodal Scene Encoder (i) creates a holistic representation used by both the Temporally-Grounded Interaction Decoder (ii) and the Location-Conditioned Pose Diffusion module (iii). Future queries are refined via past memory attention and are then decoded into future interaction maps, which further condition the prediction of future interaction poses. 
  }
  \label{fig:framework}
  \vspace{-0.2cm}
\end{figure*}

\subsection{Problem Formulation}
The goal of future interaction prediction is to predict both \textit{where} and \textit{how} a person will interact with objects in the near future. 
Following \fiction~\cite{Ashutosh_2025_CVPR}, this involves
predicting (i) a future interaction location map $\hat{\mathbf{Y}} \in [0,1]^{G\times G\times G}$ over the environment discretized into $G^3$ voxels, and (ii) distributions $\mathbb{P}(\theta | \mathbf{n})$ over SMPL~\cite{loper2015smpl} body pose parameters $\theta$ during interactions at location $\mathbf{n}$.
In doing so, \fiction~predicts future interaction locations as an unordered set corresponding to all interactions within the prediction horizon, without modeling when they occur.
A key insight of our work is that explicitly incorporating such information is highly effective in providing more informative future predictions, leading to better results for both interaction localization and body pose prediction.
Thus, in this work, we aim to predict temporally-grounded interaction maps $\hat{\mathbf{Y}}_k$ and corresponding pose distributions $\mathbb{P}_k(\theta | \mathbf{n})$ for each future time \mbox{interval $k$}.

To make these predictions, we rely on multimodal inputs from an observation window of $T_o$ seconds. These inputs consist of egocentric RGB video frames $\mathcal{V}=\{v_t\}_{t=1}^{T_o}$, the person's body motion $\mathcal{P}=\{\theta_t\}_{t=1}^{T_o}$ represented as SMPL body poses, and a semantic voxel grid $\mathcal{E} \in \{0,\ldots,N_{\mathrm{obj}}\}^{G\times G\times G}$. Here, $\mathcal{E}(i,j,m)$ denotes the semantic label of the object occupying the voxel $(i,j,m)$, with $N_{\mathrm{obj}}$ being the number of object categories and $0$ representing an empty voxel. The person's trajectory during the observation window is represented in the same voxel coordinate system as $\mathcal{X}^{\mathrm{traj}} = \{\mathbf{x}_t\}_{t=1}^{T_o}$,
where $\mathbf{x}_t\in\mathbb{R}^3$ denotes the actor's location at timestep $t$.
Finally, the interactions observed during this window are given as a sequence of multi-hot voxel grids $\mathbf{X}^{\mathrm{o}} \in\{0,1\}^{T_o\times V}$, where $V=G^3$ is the number of voxels, marking the voxels in which an interaction occurs at each observed timestep.

Given these inputs, we aim to predict the interaction locations and related poses over a prediction horizon $T_f$, with an additional buffer of $T_a$ seconds.
To predict the temporally-ordered interaction locations, we partition the future interval $[T_o + T_a + 1, \; T_o + T_a + T_f]$ into $K$ equally spaced temporal bins. Then, for each bin $k \in \{0,\ldots,K-1\}$, our model predicts an interaction probability map $\hat{\mathbf{Y}}_k \in [0,1]^{G\times G\times G}$, where $\hat{\mathbf{Y}}_k(i,j,m)$ denotes the probability of an interaction occurring at voxel $(i,j,m)$ during the temporal bin $k$. Following \fiction~\cite{Ashutosh_2025_CVPR}, interactions are defined as hand-object contact with objects manipulated during the activity (\eg, opening a refrigerator or grasping a cup).
The predicted interaction locations are then used to condition the estimation of body poses, expressed as the conditional distribution over the SMPL parameters $\mathbb{P}_k(\theta | \mathbf{n})$.

\subsection{Learning Future Interactions with \method{}}
To address the task in question, we propose \method{}.
As shown in Figure~\ref{fig:framework}, our proposed model consists of three main components: (i) a Multimodal Scene Encoder that integrates the input modalities into a shared representation, (ii) a Temporally-Grounded Interaction Decoder that predicts future interaction locations across temporal bins, and (iii) a Location-Conditioned Pose Diffusion module that generates corresponding body poses conditioned on the predicted interactions. We discuss these three components in detail below.

\subsubsection{Multimodal Scene Representation}
The first component of \method{} is the transformer-based Multimodal Scene Encoder (Figure~\ref{fig:framework}(i)), which processes and combines multiple input modalities to obtain expressive features for the subsequent modules. 
As different modalities have different structures, we first employ modality-specific encoders to map each modality into a shared token space. 
More specifically, the video frames are processed by a frozen backbone followed by a temporal transformer; the semantic voxel grid is processed by a 3D convolutional network; the actor's trajectory is embedded into a sequence of learnable trajectory tokens; and
the body motion is encoded using a spatiotemporal transformer.
Further details and input modality ablations are provided in the supplementary.

After obtaining the modality-specific token sequences, a learned modality embedding, indicating whether a token originates from the video, 3D environment, actor trajectory, or body motion, is added to each token. The token sequences are then concatenated, with learned separator tokens inserted between them, and processed by the multimodal transformer encoder.
Through self-attention of the encoder, the model can jointly reason about visual appearance, scene geometry, actor trajectory, and body motion, producing a shared latent representation that serves as input to both the interaction decoder and the pose diffusion model.

\subsubsection{Temporally-Grounded Interaction Decoder}
\label{sec:temporal-decoder}
The second component of our proposed model is the Temporally-Grounded Interaction Decoder (Figure~\ref{fig:framework}(ii)).
To explicitly model how future interactions unfold over time, we introduce learnable query tokens, one for each future temporal bin.
These tokens are processed by the proposed interaction decoder together with additional context from past interactions and subsequently decoded into interaction probability maps.
Specifically, we parameterize the future queries $\mathbf{q}_k\in\mathbb{R}^{C}$ for each temporal bin $k$ as:
\begin{equation}
\mathbf{q}_k = \mathbf{e}_k + \alpha\mathbf{r}_k,
\end{equation}
%
%
where $\mathbf{e}_k$ is initialized with a sinusoidal encoding of the $k$-th future temporal bin, $\mathbf{r}_k$ is a learnable residual vector and $\alpha$ is a scaling factor, which we fix to 0.1.
To better capture future interaction dynamics, we leverage the temporal context provided by past interactions. To this end, we introduce two complementary sets of tokens: \textit{past interaction tokens}, encoding previously observed interaction locations, and \textit{past transition tokens}, modeling how these interactions evolve over time.



\begin{table*}[t]
\caption{\textbf{Future interaction location and pose prediction.} PR denotes PR-AUC; Ch denotes Chamfer distance; M denotes MPJPE; and PA denotes PA-MPJPE. Time indicates training with temporal-bin supervision, and $\mathbf{X}^{\mathrm{o}}$ indicates that observed past interactions are given as input.
$^\dagger$Numbers reported in~\cite{Ashutosh_2025_CVPR} with EgoVLPv2 features.
\method{} outperforms all \fiction{} variants even without past interactions.}
\label{tab:results-comparisons}
\vspace{-0.1cm}
\centering
\resizebox{1.8\columnwidth}{!}{%
\begin{tabular}{lcc cccc cccc cccc}
\toprule
& & & \multicolumn{4}{c}{Cooking} & \multicolumn{4}{c}{Bike Repair} & \multicolumn{4}{c}{Health} \\
\cmidrule(lr){4-7} \cmidrule(lr){8-11} \cmidrule(lr){12-15}
Method & Time & $\mathbf{X}^{\mathrm{o}}$
& PR $\uparrow$ & Ch $\downarrow$ & M $\downarrow$ & PA $\downarrow$
& PR $\uparrow$ & Ch $\downarrow$ & M $\downarrow$ & PA $\downarrow$
& PR $\uparrow$ & Ch $\downarrow$ & M $\downarrow$ & PA $\downarrow$ \\
\midrule
HierVL~\cite{ashutosh2023hiervl}          & \xmark & \xmark & 11.2 & 11.0 & \na & \na & 10.6 & 11.3 & \na & \na & 7.8  & 51.3 & \na & \na \\
OCT~\cite{liu2022joint}                   & \xmark & \xmark & 16.9 & 9.0  & \na & \na & 13.3 & 9.4  & \na & \na & 11.2 & 44.8 & \na & \na \\
OccFormer~\cite{zhang2023occformer}       & \xmark & \xmark & 13.6 & 9.8  & \na & \na & 14.0 & 10.0 & \na & \na & 10.3 & 46.5 & \na & \na \\
VoxFormer~\cite{li2023voxformer}          & \xmark & \xmark & 15.1 & 9.5  & \na & \na & 14.1 & 10.5 & \na & \na & 9.9  & 46.5 & \na & \na \\
4D Humans~\cite{goel2023humans}           & \xmark & \xmark & \na & \na & 473 & 65 & \na & \na & 492 & 125 & \na & \na & 307 & 72 \\
T2M-GPT~\cite{zhang2023generating}        & \xmark & \xmark & \na & \na & 397 & 65 & \na & \na & 470 & 117 & \na & \na & 276 & 70 \\
T2M-GPT-FT~\cite{zhang2023generating}     & \xmark & \xmark & \na & \na & 264 & 61 & \na & \na & 410 & 99  & \na & \na & 221 & 66 \\
Video-to-pose~\cite{Ashutosh_2025_CVPR}   & \xmark & \xmark & \na & \na & 267 & 60 & \na & \na & 402 & 97  & \na & \na & 226 & 66 \\
\fiction~\cite{Ashutosh_2025_CVPR}$\dagger$ & \xmark & \xmark & 21.0 & 7.4 & 229 & 56 & 18.7 & 7.2 & 372 & 91 & 12.7 & 41.7 & 172 & 62 \\
\midrule
\multicolumn{15}{l}{\textit{\footnotesize Trained with Omnivore features}} \\
\fiction~\cite{Ashutosh_2025_CVPR} & \xmark & \xmark & 12.7 & 11.6 & 293 & 59 & 5.8 & 12.8 & 415 & 98  & 3.5 & 51.9 & 209 & 71 \\
\fiction~\cite{Ashutosh_2025_CVPR} & \cmark & \xmark & 13.2 & 10.1 & 293 & 59 & 6.8 & 12.3 & 415 & 98  & 4.9 & 52.5 & 209 & 71 \\
\fiction~\cite{Ashutosh_2025_CVPR} & \cmark & \cmark & 14.3 & 11.2 & 283 & 60 & 7.4 & 12.5 & 403 & 104 & 4.3 & 53.8 & 198 & 71 \\
\method & \cmark & \xmark & \underline{26.2} & \underline{3.8} & \underline{199} & \underline{54} & \underline{25.6} & \textbf{3.9} & \underline{297} & \underline{83} & \underline{44.7} & \underline{3.7} & \underline{130} & \underline{56} \\
\rowcolor{oursbg}
\method{}~(Ours) & \cmark & \cmark & \textbf{34.0} & \textbf{3.7} & \textbf{187} & \textbf{53} & \textbf{29.2} & \underline{4.4} & \textbf{282} & \textbf{83} & \textbf{53.7} & \textbf{2.5} & \textbf{130} & \textbf{54} \\
\bottomrule
\end{tabular}%
}
\end{table*}

To obtain \textit{past interaction tokens}
we first define a learnable voxel embedding table $\mathbf{W}^{\mathrm{vox}} $, shared across all timesteps, with one embedding  $\w_v \in \mathbb{R}^C$ for each voxel $v$ in the 3D grid. Given the observed interaction maps $\mathbf{X}^{\mathrm{o}}$, we retrieve the embeddings corresponding to its active voxels and average them to obtain a single interaction token for each timestep
%
\begin{equation}
\mathbf{h}_t = \frac{1}{|A_t|} \sum_{v\in A_t} \w_v,
\end{equation}
where $A_t$ is the set of active interaction voxels at timestep $t$.
For timesteps with no active interactions, we mask out the corresponding token.
To emphasize the temporal progression of interactions, we additionally introduce \textit{past transition tokens}, which are computed as the differences between consecutive interaction tokens,~\ie $\boldsymbol{\delta}_t = \mathbf{h}_t-\mathbf{h}_{t-1}$.
The interaction and transition tokens are then concatenated and augmented with temporal positional embeddings to form the joint past interaction memory $\mathbf{H}^{\mathrm{past}}$.
As shown in Figure~\ref{fig:framework}, we condition the decoding on $\mathbf{H}^{\mathrm{past}}$ by concatenating it with the learnable future queries $\mathbf{q}_k$. This enables the decoder self-attention layers to jointly reason over the observed interaction history and future predictions, allowing information to propagate directly from past interactions to future query representations. Meanwhile, interleaved cross-attention with the multimodal scene representation enables the decoder to generate scene-aware future representations.

%
%
%

Decoded future queries $\tilde{\mathbf{q}}_k$ are further refined with the help of the decoded past interaction memory $\tilde{\mathbf{H}}^{\mathrm{past}}$. Specifically, we apply a gated residual update to $\tilde{\mathbf{q}}_k$, allowing them to adaptively incorporate past interaction context from $\tilde{\mathbf{H}}^{\mathrm{past}}$ while preserving the multimodal scene information acquired through decoder cross-attention.
Formally, the final query representations $\mathbf{q}^{\mathrm{out}}_k$ are computed as:
\begin{align}
    \mathbf{c}^{\mathrm{int}}_k &= \mathrm{CrossAttn} (\tilde{\mathbf{q}}_k, \tilde{\mathbf{H}}^{\mathrm{past}}, \tilde{\mathbf{H}}^{\mathrm{past}}), \\
    \mathbf{g}_k &= \sigma\left(\mathrm{MLP}\left([\tilde{\mathbf{q}}_k;\mathbf{c}^{\mathrm{int}}_k]\right)\right),\\
    \mathbf{q}^{\mathrm{out}}_k& = \mathrm{LN}\left(\tilde{\mathbf{q}}_k + \mathbf{g}_k\mathbf{c}^{\mathrm{int}}_k\right), 
\end{align}
where $\mathbf{c}^{\mathrm{int}}_k$ are obtained from $\tilde{\mathbf{q}}_k$ by attending to decoded past interactions, and $\mathbf{g}_k$ is a learnable gate that controls the overall contribution of the observed interaction history to the $k$-th future representation. 

\paragraph{Interaction Prediction}
We harness the resulting query features $\mathbf{q}^{\mathrm{out}}_k$ to perform the interaction prediction task.
Specifically, these queries are projected to voxel logits $\mathbf{Z}\in\mathbb{R}^{K\times V}$, for computing the interaction probability maps $\hat{\mathbf{Y}}_k$ at each future temporal bin. 
These interaction predictions are supervised with a combination of two losses. The first is a binary cross-entropy loss $\mathcal{L}_{\mathrm{BCE}}$, weighted to counteract the imbalance between interaction and non-interaction voxels. 
The second loss is a reachability loss $\mathcal{L}_{\mathrm{reach}}$, which encourages spatially coherent interaction predictions. We design $\mathcal{L}_{\mathrm{reach}}$ as a margin loss, where probability mass is penalized proportionally to its distance from the ground truth interaction location with a margin $m$,
\begin{equation}
\mathcal{L}_{\mathrm{reach}} = \sum_v p_v \, \max \left(0, d(v,v^{\mathrm{gt}})-m \right),
\end{equation}
where $p_v$ denotes the predicted interaction probability at voxel $v$, $v^{\mathrm{gt}}$ is the interaction voxel, and $d(\cdot,\cdot)$ is the Euclidean distance in voxel space.  The underlying intuition is that, even when a prediction falls outside the correct voxel, predictions closer to the ground truth are more feasible than those farther away.
As $v^{\mathrm{gt}}$, we use the interaction location sampled to supervise the pose prediction, which is drawn at every iteration from the ground-truth contacts. This couples the predicted interaction map with the interaction used to supervise the pose, so that both tasks are trained on the same instance.

The final interaction objective combines the weighted binary cross-entropy loss with the reachability loss, weighted by a scaling factor $\beta$, which we set to $0.01$:
\begin{equation}
    \mathcal{L}_{\mathrm{interaction}} = \mathcal{L}_{\mathrm{BCE}} + \beta\mathcal{L}_{\mathrm{reach}}.
\end{equation}
Results using the distance to the nearest ground-truth contact and for different values of $\beta$, are shown in the supplementary.

\subsubsection{Location-Conditioned Pose Diffusion}
Besides predicting \textit{where} interactions will occur, we also want to know \textit{how} a person will interact with those objects.
For this, we introduce Location-Conditioned Pose Diffusion (see Figure~\ref{fig:framework}(iii)) as the third component of \method{}.
Unlike \fiction~\cite{Ashutosh_2025_CVPR}, which uses a CVAE~\cite{sohn2015learning}, we formulate pose prediction as a denoising diffusion process~\cite{ho2020denoising}, enabling the generation of more diverse body poses. Moreover, by conditioning the diffusion process on both the multimodal scene representation and the predicted interaction locations, we couple pose generation with interaction forecasting, encouraging spatially consistent predictions. This coupling further enables joint optimization of all components, allowing information to propagate between the two tasks.

To condition the pose generation, the previously predicted interactions $\hat{\mathbf{Y}}_k$ are encoded by a lightweight 3D convolutional network to produce an interaction representation $\mathbf{z}^{\mathrm{map}}_k$. Meanwhile, the queried interaction location $\mathbf{n}$ is embedded using the same coordinate-wise embedding scheme adopted for the actor trajectory, yielding a location representation $\mathbf{z}^{\mathrm{loc}}_k$. The two representations are concatenated to form the interaction pose conditioning vector $\mathbf{c}^{\mathrm{pose}}_k= [\mathbf{z}^{\mathrm{map}}_k;\mathbf{z}^{\mathrm{loc}}_k]$.

This conditioning vector is used in our denoising network, which is implemented as a sequence of residual blocks with feed-forward layers and cross-attention, operating on the SMPL pose representation.
In each block, the current pose features first attend to the shared multimodal encoder representation through cross-attention, providing global context about the observed scene, body motion, and activity.
The interaction conditioning vector $\mathbf{c}^{\mathrm{pose}}_k$ and diffusion timestep embedding are then separately mapped to FiLM scale and shift parameters~\cite{perez2018film}, whose corresponding terms are summed in each denoising block.
We justify these architectural choices against other variants, including transformer- and graph-based variants, in the supplementary material.

Our model is trained using the standard diffusion noise prediction objective, weighted by $\lambda_{\mathrm{mse}} = 0.5$, together with an auxiliary
loss $\mathcal{L}_{\mathrm{reg}}$ comprising two terms: an $L_2$ loss between predicted and ground-truth SMPL rotation matrices, and an $L_1$ loss between predicted and ground-truth pelvis-relative 3D joint locations. The overall pose loss is defined as
\begin{equation}
    \mathcal{L}_{\mathrm{pose}} = \lambda_{\mathrm{mse}}\mathcal{L}_{\mathrm{mse}} + \mathcal{L}_{\mathrm{reg}}.
\end{equation}
During training, one interaction is randomly sampled from the ground-truth interaction maps to supervise the diffusion model. At inference, body pose generation is conditioned on a queried interaction location, allowing the model to generate poses for arbitrary interaction hypotheses.

\begin{table*}[t]
\caption{\textbf{Temporal interaction localization.} Top-1 and Top-5 voxel accuracy and percentage of top-ranked predictions within 1 and 2 voxels of a ground-truth interaction, computed per bin and averaged. All values are percentages; higher is better. 
Time and $\mathbf{X}^{\mathrm{o}}$ as in Tab.~\ref{tab:results-comparisons}.}
\label{tab:temporal-empty}
\vspace{-0.2cm}
\centering
\resizebox{\textwidth}{!}{%
\begin{tabular}{lcc cccc cccc cccc}
\toprule
& & & \multicolumn{4}{c}{Cooking} & \multicolumn{4}{c}{Bike Repair} & \multicolumn{4}{c}{Health} \\
\cmidrule(lr){4-7} \cmidrule(lr){8-11} \cmidrule(lr){12-15}
Method & Time & $\mathbf{X}^{\mathrm{o}}$
& Top-1 & Top-5 & $\leq$1 vox & $\leq$2 vox
& Top-1 & Top-5 & $\leq$1 vox & $\leq$2 vox
& Top-1 & Top-5 & $\leq$1 vox & $\leq$2 vox \\
\midrule
Activity Prior &  &  & 2.0 & 9.6 & 4.7 & 16.6 & 0.0 & 1.1 & 0.0 & 0.0 & 0.0 & 0.0 & 0.0 & 0.0 \\
Activity-Time Prior &  &  & 2.0 & 13.6 & 4.7 & 16.6 & 0.0 & 1.1 & 4.8 & 7.0 & 0.0 & 0.2 & 0.4 & 1.7 \\
Scene Prior &  &  & 9.7 & 23.2 & 36.6 & 55.1 & 0.0 & 1.8 & 1.6 & 11.3 & 0.0 & 0.5 & 0.6 & 6.3 \\
Scene-Time Prior &  &  & 9.3 & 25.1 & 32.8 & 50.4 & 0.6 & 3.1 & 5.6 & 19.8 & 0.0 &  0.5 & 0.4 & 6.3 \\
\midrule
\fiction{}~\cite{Ashutosh_2025_CVPR} & \xmark & \xmark & 5.9 & 21.8 & 24.2 & 40.4 & 11.8 & 11.8 & 11.8 & 11.8 & 3.9 & 7.0 & 5.8 & 12.2 \\
\fiction{}~\cite{Ashutosh_2025_CVPR} & \cmark & \xmark & 2.8 & 7.3 & 6.7 & 12.3 & 11.7 & 12.0 & 11.7 & 12.0 & 5.6 & 7.0 & 6.5 & 9.3 \\
\fiction{}~\cite{Ashutosh_2025_CVPR} & \cmark & \cmark & 6.1 & 12.4 & 13.5 & 20.4 & 11.7 & 12.8 & 12.0 & 13.1 & 5.4 & 5.9 & 6.0 & 7.4 \\
\method{} & \cmark & \xmark & \underline{17.0} & \underline{48.2} & \underline{54.2} & \textbf{84.9} & \underline{12.2} & \underline{31.8} & \underline{35.1} & \underline{66.1} & \underline{41.7} & \underline{68.9} & \underline{68.4} & \textbf{88.0} \\
\rowcolor{oursbg}
\method{} (Ours) & \cmark & \cmark & \textbf{34.5} & \textbf{67.4} & \textbf{67.2} & \underline{84.7} & \textbf{17.5} & \textbf{40.7} & \textbf{43.5} & \textbf{67.9} & \textbf{58.2} & \textbf{77.0} & \textbf{76.8} & \underline{81.6} \\
\bottomrule
\end{tabular}%
}
\end{table*}

\subsection{Joint Optimization}
While previous work trains interaction prediction and pose generation in separate stages,
we argue that joint optimization of these components is crucial, allowing each task to benefit from the complementary information provided by the other.
Although the interaction forecasting and pose prediction modules share the multimodal encoder, they exhibit different optimization dynamics. In practice, the interaction prediction objective converges substantially faster than the diffusion objective. Optimizing both tasks from the beginning, therefore, biases the shared encoder toward interaction localization, limiting its ability to learn representations suitable for future body pose prediction.
To mitigate this, we employ a phased training strategy to balance the two objectives. Training begins with a short pose-only warm-up stage.
Then, the interaction objective is introduced gradually using a linear weighting schedule,
\begin{equation}
\mathcal{L} = \mathcal{L}_{\mathrm{pose}} + \lambda(t) \mathcal{L}_{\mathrm{interaction}},
\end{equation}
where $\lambda(t)$ increases linearly from $0$ to $1$ during the transition stage. After the warm-up period, both objectives are optimized jointly. This curriculum consistently stabilizes optimization and improves both interaction forecasting and body pose prediction.
%
%

\section{Experiments}

\paragraph{Benchmark}
We use the future interaction dataset from \fiction~\cite{Ashutosh_2025_CVPR}, built on Ego-Exo4D~\cite{grauman2024ego}. It comprises egocentric videos and SLAM-derived trajectories captured with Aria glasses, globally registered SMPL body poses, semantic 3D scene geometry, and hand-object interaction annotations, all aligned in a shared coordinate frame. 
It spans three activity domains, namely Cooking, Bike Repair, and Health, across 67 unique physical settings.
We use the released annotations and dataset split without modifications. Unlike \fiction, we retain the interaction timestamps and partition the annotations into temporally ordered future intervals.

\paragraph{Baselines}
We compare against \fiction~\cite{Ashutosh_2025_CVPR}, 
which introduced the future interaction prediction benchmark and the evaluation protocol adopted in this work.
The original results were obtained using EgoVLPv2 visual features~\cite{pramanick2023egovlpv2}, which are not publicly available. Therefore, we also reproduce \fiction~using Omnivore features~\cite{girdhar2022omnivore}, matching the visual backbone used by our model.
Additionally, we compare to two enhanced versions of \fiction. The first uses the same temporal bins and annotations as \method, adapting its output to predict one interaction map per bin while otherwise preserving its original architecture. The second also includes explicit past interaction information, for which we provide \fiction~with $\mathbf{X}^{\mathrm{o}}$ as additional input tokens, encoded as in \method~(\cref{sec:temporal-decoder}).
Furthermore, we compare with strong baselines from related fields: HierVL~\cite{ashutosh2023hiervl} from long-term anticipation, OCT~\cite{liu2022joint} from interaction-hotspot prediction, OccFormer~\cite{zhang2023occformer} and VoxFormer~\cite{li2023voxformer} from voxel-based 3D prediction, and 4D Humans~\cite{goel2023humans} and T2M-GPT~\cite{zhang2023generating} from pose prediction.
We also evaluate a version of T2M-GPT fine-tuned on our target dataset, denoted as T2M-GPT-FT.
For these methods, we report the results of their adapted versions from~\cite{Ashutosh_2025_CVPR}. 

\paragraph{Metrics}
Since prior methods do not produce temporally resolved predictions, we aggregate ours across time bins and follow the single-bin evaluation protocol of \fiction.
For interaction location forecasting, we report the Chamfer distance, measuring spatial error in voxel units, and the area under the precision-recall curve (PR-AUC), evaluating the quality of the predicted interaction probability maps.
For interaction pose prediction, we report Mean Per-Joint Position Error (MPJPE) and Procrustes-Aligned MPJPE (PA-MPJPE), both reported in millimeters. 
Following \fiction, we predict SMPL pose parameters and use the shape parameters from the observed pose sequence $\mathcal{P}$ for reconstruction. As in~\cite{Ashutosh_2025_CVPR}, we report the best of $N_{\mathrm{s}}{=}5$ samples for all methods. Results for additional values of $N_{\mathrm{s}}$ are in the supplementary.

\paragraph{Implementation details}
For the egocentric video, we use the pre-extracted Omnivore Swin-L features~\cite{girdhar2022omnivore} released with Ego-Exo4D~\cite{grauman2024ego}.
During training, we apply online yaw-rotation augmentation by uniformly drawing an angle from $\{0^\circ, 90^\circ, 180^\circ, 270^\circ\}$ and rotating the semantic voxel grid, poses, trajectories and interaction annotations around the vertical axis accordingly. 
We train for 20 epochs with learning rates of $5 \times 10^{-5}$ and $3 \times 10^{-5}$ for the interaction and pose branches, respectively. Training starts with a pose-only warm-up for $10\%$ of the steps, followed by the transition stage for $5\%$ of the steps. The weighted binary cross-entropy loss uses a positive weight of $20$, corresponding to the square root of the negative-to-positive imbalance ratio. We initialize residual vectors to be mutually orthogonal and set the scaling factor $\alpha=0.1$.
We use $K=4$ bins and $m=1$ for the margin.
As in \fiction, we set $T_o = 30s$, $T_a= 5s$, $T_f = 180s$.
More implementation details are in the supplementary.


\subsection{Results}

\begin{table}[t]
\caption{\textbf{Effect of temporal granularity.} 
Predicting interactions across time greatly improves overall performance. 
}
\vspace{-0.1cm}
\label{tab:bins-ablation}
\centering
\resizebox{\columnwidth}{!}{%
\begin{tabular}{lcccccc}
\toprule & \multicolumn{2}{c}{Cooking} & \multicolumn{2}{c}{Bike Repair} & \multicolumn{2}{c}{Health} \\
\cmidrule(lr){2-3} \cmidrule(lr){4-5} \cmidrule(lr){6-7}
& PR $\uparrow$ & Ch $\downarrow$ & PR $\uparrow$ & Ch $\downarrow$ & PR $\uparrow$ & Ch $\downarrow$ \\
\midrule
Ours w/ 1 bin & 28.9 & 4.5 & 22.2 & 4.9 & 50.2 & 3.1 \\
\rowcolor{oursbg} Ours w/ 4 bins & 34.0 & \textbf{3.7} & \textbf{29.2} & \textbf{4.4} & 53.7 & \textbf{2.5} \\
Ours w/ 8 bins & \textbf{34.2} & 4.0 & 24.3 & 4.5 & \textbf{53.8} & 3.0 \\
Ours w/ 16 bins & 32.7 & 4.0 & 27.2 & \textbf{4.4} & 52.5 & 3.0 \\
Ours w/ 32 bins & 32.7 & 4.1 & 29.0 & 4.5 & 53.7 & 3.1 \\
\bottomrule
\end{tabular}%
}
\end{table}

We show our main results in Table~\ref{tab:results-comparisons}, finding that our method achieves the best overall performance for both interaction localization and interaction pose prediction.
When using the same visual features, \method~improves upon \fiction~in all three scenarios in both tasks, for instance, by $49.4$ percentage points in PR-AUC and $68$\,mm MPJPE in the Health scenario.
Even compared to the results reported in~\cite{Ashutosh_2025_CVPR}, \method~outperforms \fiction~on all metrics and
domains, with and without past interactions.
The same holds when comparing to task-specific baselines from related fields, none of which are able to match the performance of \method.
The results also show that the enhanced \fiction~with supervision and inputs identical to our method does not close this gap: temporal supervision and past interactions bring only small changes,
and \method~without past interactions already outperforms every \fiction~variant by a large margin, with past interactions further improving results.
These results show that introducing temporal structure and joint training substantially improves performance in both tasks. 

\begin{table}[t]
\caption{\textbf{Impact of interaction forecasting components.} The combination of the proposed components results in the highest performance.}
\label{tab:interaction-ablation}
\vspace{-0.2cm}
\centering
\resizebox{\columnwidth}{!}{%
\begin{tabular}{lcccccc}
\toprule
& \multicolumn{2}{c}{Cooking} & \multicolumn{2}{c}{Bike Repair} & \multicolumn{2}{c}{Health} \\
\cmidrule(lr){2-3} \cmidrule(lr){4-5} \cmidrule(lr){6-7}
& PR$\uparrow$ & Ch $\downarrow$ & PR$\uparrow$ & Ch $\downarrow$ & PR$\uparrow$ & Ch $\downarrow$ \\
\midrule
Enc. + Fut. Dec. & 25.6 & 4.1 & 18.5 & 5.6 & 38.5 & 3.7 \\
+ Past Interactions     & 32.7 & \textbf{3.7} & 24.8 & 5.2 & 48.6 & 3.4  \\
+ Past Mem. Attention & 33.1 & 3.9 & 25.0 & 5.5 & 51.5 & 3.7 \\
+ Past Transitions      & 33.4 & 4.1    & 28.3 & 5.1    & 52.0 & 3.0    \\ 
\rowcolor{oursbg} + Joint Optimization  & \textbf{34.0} & \textbf{3.7} & \textbf{29.2} & \textbf{4.4}  & \textbf{53.7} & \textbf{2.5} \\
\bottomrule
\end{tabular}%
}
\end{table}


Next, we evaluate the temporal quality of our predictions by measuring the interaction localization performance across time, as shown in Table~\ref{tab:temporal-empty}. We compare \method~to the three \fiction~variants of Table~\ref{tab:results-comparisons} and four temporal baselines. 
For the original \fiction, we replicate its prediction across the temporal bins. For the temporally supervised variants, we keep the original architecture but predict one interaction map per bin, trained with the same annotations as \method.
For the temporal baselines, we rely on frequency priors estimated from the training set: the \emph{Activity Prior} captures the spatial distribution of interactions for each activity, the \emph{Activity-Time Prior} estimates a separate distribution for each activity and future time bin, the \emph{Scene Prior} captures scene-specific interaction locations, and the \emph{Scene-Time Prior} additionally models how these locations vary over the prediction horizon.
Since the scene priors are undefined for 3D scenes not present in the training set, samples from unseen scenes fall back to the corresponding activity prior.
Results on the subset of 3D scenes shared between test and training are reported in the supplementary.

All metrics are computed per bin and averaged over all time bins, including those without ground-truth interactions.
A bin is predicted as empty when its maximum voxel probability is below $0.5$.
\method~consistently outperforms all \fiction~variants and frequency-based priors across the three domains, indicating that its predictions cannot be explained solely by \mbox{activity-,} scene-, or time-specific spatial biases, and that adding temporal supervision and past interactions does not make \fiction{} competitive. 
The supplementary material reports results with other thresholds, which confirm the same trends.
Overall, these results demonstrate that \method~effectively localizes future interactions across different time intervals, outperforming baselines that receive the same temporal supervision.


\begin{figure*}[t]
  \centering
  \includegraphics[width=0.95\linewidth]{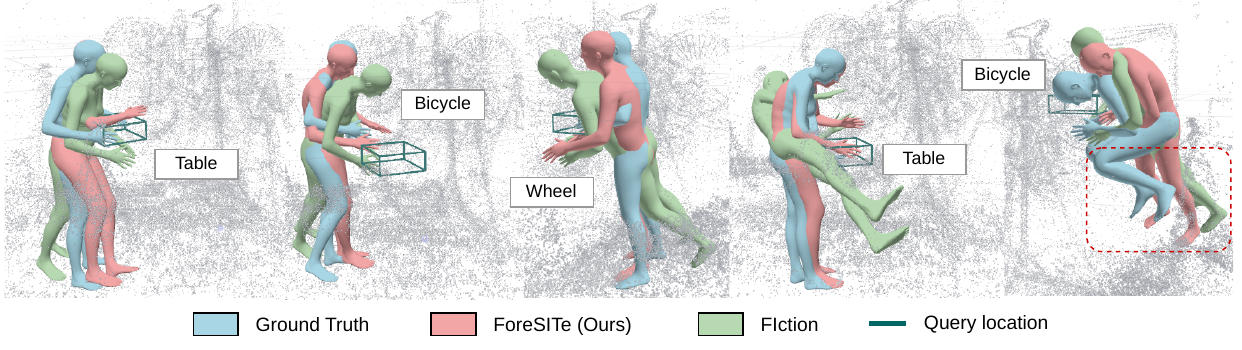}
  \caption{\textbf{Qualitative comparison of future interaction pose prediction over time.} We show poses predicted for the same scene across subsequent time steps. A failure case is shown on the right, particularly pronounced in the red box.}
  \label{fig:pose-qualitative}
  \vspace{-0.2cm}
\end{figure*}


\begin{table}[t]
\caption{\textbf{Impact of pose prediction components.} Our pose diffusion outperforms the previous CVAE approach. Joint optimization with interaction prediction further improves its performance.}  
\label{tab:pose-ablation}
\vspace{-0.2cm}
\centering
\resizebox{\columnwidth}{!}{%
\begin{tabular}{lcccccc}
\toprule
& \multicolumn{2}{c}{Cooking} & \multicolumn{2}{c}{Bike Repair} & \multicolumn{2}{c}{Health} \\
\cmidrule(lr){2-3} \cmidrule(lr){4-5} \cmidrule(lr){6-7}
& M $\downarrow$ & PA $\downarrow$ & M $\downarrow$ & PA $\downarrow$ & M$\downarrow$ & PA $\downarrow$ \\
\midrule
Encoder + Pose CVAE & 292 & 52 & 379 & 98 & 155 & 65 \\
+ Yaw Rotation Aug. & 286 & 53 & 340 & 96 & 151 & 61 \\
+ Pose Diffusion & 243 & \textbf{51} & 303 & 89 & 139 & 57 \\
\rowcolor{oursbg} + Joint Optimization & \textbf{187} & 53 & \textbf{282} & \textbf{83} & \textbf{130} & \textbf{54} \\
\bottomrule
\end{tabular}%
}
\end{table}

\subsection{Ablation Studies}

\paragraph{Benefits of predicting interactions across time}
Table~\ref{tab:bins-ablation} analyzes the effect of the temporal resolution used to partition the prediction horizon.
Using a single bin, \ie, ignoring the temporal aspect as in prior work, yields the lowest PR-AUC and highest Chamfer distance across all three domains, confirming the importance of modeling when interactions occur.
Overall, four temporal bins provide the best trade-off across metrics and activity domains, achieving the lowest Chamfer distance on Cooking and Health.
Further increasing temporal resolution yields only marginal PR-AUC improvements or slightly degrades performance, likely due to increasingly sparse supervision.
Indeed, in the training set, the proportion of bins without ground-truth interactions increases from at most 7.2\% with four bins to 28\%, 47\%, and 50\% with 32 bins for Cooking, Bike Repair, and Health, respectively.
As a result, fewer training samples supervise each future query, while non-empty bins contain fewer positive voxels, making the prediction task increasingly sparse.
Additional results, including pose metrics, are provided in the supplementary.

\paragraph{Interaction location forecasting components}
Table~\ref{tab:interaction-ablation} ablates the components of the interaction location forecasting architecture, starting from only decoding the future queries. 
The results show that combining conditioning on past interactions, attention to the past interaction memory, explicit modeling of transitions between consecutive interaction states, and joint training of the interaction and pose branches yields the best performance across domains in terms of both PR-AUC and Chamfer distance.
These results highlight the benefits of modeling past interactions and their
evolution, and show that jointly learning location and pose provides
complementary supervision that improves localization.

\paragraph{Interaction pose prediction components}
Table~\ref{tab:pose-ablation} evaluates the main components of the interaction pose prediction branch. First, we find that yaw-rotation augmentation improves pose accuracy.
Second, replacing the CVAE used in \fiction~with the proposed diffusion model substantially reduces MPJPE across all activity scenarios. Third, jointly training pose prediction with interaction localization 
further improves pose accuracy, suggesting that predicted interaction locations provide useful spatial context for generating poses better grounded in the environment.

\begin{table}[t]
\caption{\textbf{Pose prediction with predicted query locations.} M denotes MPJPE and PA denotes PA-MPJPE (both in mm). 
}
\vspace{-0.15cm}
\label{tab:predicted-query}
\centering
\resizebox{\columnwidth}{!}{%
\begin{tabular}{l cc cc cc}
\toprule
& \multicolumn{2}{c}{Cooking} & \multicolumn{2}{c}{Bike Repair} & \multicolumn{2}{c}{Health} \\
\cmidrule(lr){2-3} \cmidrule(lr){4-5} \cmidrule(lr){6-7}
Query location & M $\downarrow$ & PA $\downarrow$ & M $\downarrow$ & PA $\downarrow$ & M $\downarrow$ & PA $\downarrow$ \\
\midrule
Ground-truth   & 187          & 53 & 282          & 83          & 130          & 54          \\
Predicted, closest target        & 183 & 52 & 267 & 82 & 124 & 54 \\
\bottomrule
\end{tabular}%
}
\end{table}


\begin{figure}[t]
  \centering
  \includegraphics[width=\linewidth]{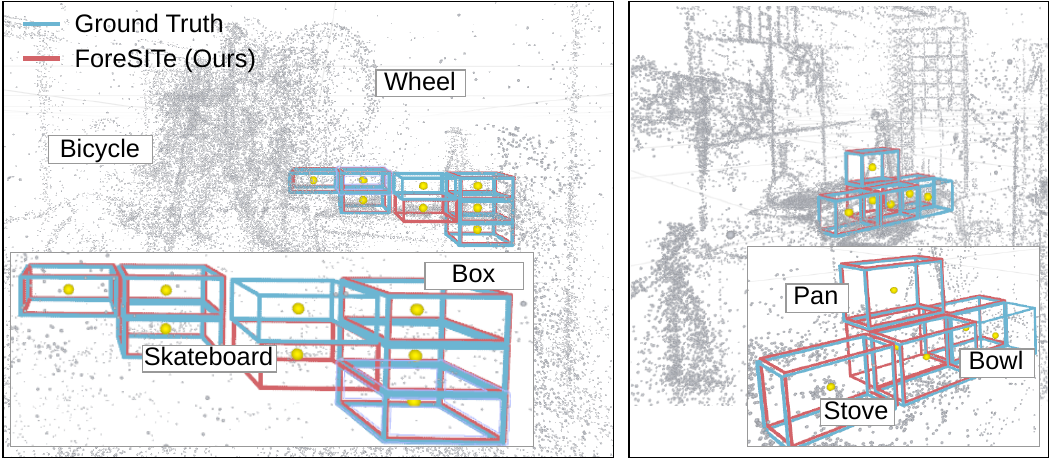}
  \caption{\textbf{Interaction location prediction results.} \method{} accurately localizes future interaction locations. 
  }
  \vspace{-0.28cm}
  \label{fig:loc-qualitative}
\end{figure}

\paragraph{Pose prediction from predicted query locations}
Following the evaluation protocol of \fiction~\cite{Ashutosh_2025_CVPR}, Table~\ref{tab:results-comparisons} evaluates pose prediction conditioned on randomly sampled ground-truth interaction locations.
To assess performance in a fully predictive setting, in Table~\ref{tab:predicted-query} we condition the pose generation on the predicted interaction location with the highest confidence.
Then, the predicted pose is evaluated against the ground-truth pose associated with the nearest ground-truth interaction location. 
Under this evaluation, 
\method~achieves errors comparable to those obtained with ground-truth queries, demonstrating that it can generate meaningful poses even from predicted locations.

\subsection{Qualitative examples}
Figure~\ref{fig:loc-qualitative} presents qualitative results on future interaction location prediction, aggregated across temporal bins for clarity. \method~largely captures the target interaction locations despite the inherent ambiguity of the task.
Figure~\ref{fig:pose-qualitative} compares future interaction pose predictions by \method~and \fiction, showing the best of 5 samples in terms of MPJPE for each method. 
Our prediction more closely matches the target body configuration and interaction posture.
Still, our method comes with limitations, such as in the right panel of Figure~\ref{fig:pose-qualitative}, where \method~is unable to fully predict the crouching pose.

\section{Conclusion}

We presented \method, a novel framework for temporally-grounded future interaction forecasting that predicts interactions across future time intervals.
By jointly optimizing interaction localization and body pose prediction, \method~exploits their complementary information to improve both tasks. 
In doing so, \method~outperforms previous methods and baselines from related fields across all three domains of the future interaction prediction benchmark. 
In future work, we plan to extend our framework to higher-resolution scene representations, dynamic objects, and longer time horizons. 


\section*{LLM Usage Statement}

Generative artificial intelligence models, specifically large language models (LLMs), namely Claude by Anthropic and ChatGPT by OpenAI, were used in the preparation of this submission. In particular, these models were used to refine and improve the manuscript text and enhance its readability. The authors reviewed and verified all AI-generated outputs and take full responsibility for the final content of the submission.
\section*{Acknowledgment}

This research was partially supported by the German Academic Exchange Service (DAAD). We also acknowledge the support of the Lamarr Institute for Machine Learning and Artificial Intelligence.
Juergen Gall has been supported by the ERC Consolidator Grant FORHUE (101044724).
{
    \small
    \bibliographystyle{ieeenat_fullname}
    \bibliography{main}
}

\clearpage
\maketitlesupplementary

This supplementary material provides additional implementation details, ablation studies, and qualitative results. 
We also provide a supplementary video presenting interaction forecasting results on two test sequences.

\section{Additional Implementation Details}

\subsection{Architecture Details}

\paragraph{Video Encoder}
The temporal encoder consists of two Transformer layers with hidden dimension $384$, $6$ attention heads, FFN dimension $1536$, and dropout $0.1$. Learnable temporal positional embeddings are added before encoding, and the resulting features are projected to the shared $512$-dimensional multimodal token space.

\paragraph{Environment Encoder}
The environment is a $G^3$ semantic voxel grid with $G=16$.
The grid is converted into per-voxel features through a learned object-category embedding lookup and processed by two $3\times3\times3$ convolutional layers with GELU activations and dropout $0.1$. The features of the occupied voxels are projected to the $512$-dimensional shared space, augmented with learned positional embeddings and normalized with Layer Normalization. Each occupied voxel becomes one environment token.

\paragraph{Trajectory Encoder}
Following \fiction~\cite{Ashutosh_2025_CVPR}, the observed trajectory at each second $t$ comprises the voxel coordinates 
of the SMPL lower-belly vertex and the Aria device orientation as a flattened $3\times3$ rotation matrix. Each coordinate is embedded using a separate learned lookup table, while the orientation is projected to the hidden dimension through a linear layer, yielding four tokens per second. All four tokens share the same sinusoidal temporal positional encoding.

\paragraph{Pose Encoder}
The pose encoder processes $30$ frames, each represented by the $9$-D rotation-matrix features of $23$ SMPL joints. Joint features are projected to a hidden dimension of $256$ and processed by a two-layer spatial Transformer followed by a two-layer temporal Transformer, each using $8$ attention heads, FFN dimension $1024$, and dropout $0.1$. Learnable positional embeddings are applied at both stages, and the output is projected to the shared $512$-dimensional multimodal space.

\paragraph{Multimodal Scene Encoder}
Video, pose, environment, and actor-trajectory tokens are augmented with modality-type embeddings, concatenated with learnable separation tokens, and processed by a four-layer Transformer encoder with hidden dimension $512$, $8$ attention heads, FFN dimension $2048$, and dropout $0.1$.

\paragraph{Temporally-Grounded Interaction Decoder}
The decoder is a two-layer Transformer decoder with hidden dimension $512$, $8$ attention heads, FFN dimension $2048$, and dropout $0.1$.
The residual component of future queries is scaled by $\alpha=0.1$.
As shown in Table~\ref{tab:ablation-alpha}, both the unscaled variant ($\alpha=1$) and the variant without the residual component ($\alpha=0$) result in worse performance.

\begin{table}[tb]
\caption{\textbf{Impact of future-query residual scaling.} We set $\alpha=0.1$, which obtains better results.}
\label{tab:ablation-alpha}
\centering
\resizebox{\columnwidth}{!}{%
\begin{tabular}{lcccccc}
\toprule
& \multicolumn{2}{c}{Cooking} & \multicolumn{2}{c}{Bike Repair} & \multicolumn{2}{c}{Health} \\
\cmidrule(lr){2-3} \cmidrule(lr){4-5} \cmidrule(lr){6-7}
& PR $\uparrow$ & Ch $\downarrow$ & PR $\uparrow$ & Ch $\downarrow$ & PR $\uparrow$ & Ch $\downarrow$ \\
\midrule
No residual ($\alpha = 0$)        & 33.3 & 4.1 & 24.8 & 5.0 & 52.6 & 2.7 \\
Unscaled res. ($\alpha = 1.0$)    & 32.4 & 4.5 & 26.1 & 5.7 & 52.7 & 2.7 \\
Scaled res. ($\alpha = 0.5$)      & \textbf{34.0} & 4.0 & 24.0 & 4.8 & 53.1 & \textbf{2.5} \\
\rowcolor{oursbg} Scaled res. ($\alpha = 0.1$) & \textbf{34.0} & \textbf{3.7} & \textbf{29.2} & \textbf{4.4} & \textbf{53.7} & \textbf{2.5} \\
\bottomrule
\end{tabular}%
}
\end{table}

\begin{table*}[t]
\caption{{\textbf{Complete ablation on time discretization.} Four bins provide a good overall trade-off across scenarios.}}
\label{tab:ablation-bins-full}
\centering
\resizebox{0.9\textwidth}{!}{%
\begin{tabular}{lcccccccccccc}
\toprule
& \multicolumn{4}{c}{Cooking} & \multicolumn{4}{c}{Bike Repair} & \multicolumn{4}{c}{Health} \\
\cmidrule(lr){2-5} \cmidrule(lr){6-9} \cmidrule(lr){10-13}
& PR $\uparrow$ & Ch $\downarrow$ & M $\downarrow$ & PA $\downarrow$
& PR $\uparrow$ & Ch $\downarrow$ & M $\downarrow$ & PA $\downarrow$
& PR $\uparrow$ & Ch $\downarrow$ & M $\downarrow$ & PA $\downarrow$ \\
\midrule
Ours w/ 1 bin   & 28.9 & 4.5 & 184 & 52 & 22.2 & 4.9 & 311 & \textbf{83} & 50.2 & 3.1 & 133 & 58 \\
\rowcolor{oursbg} Ours w/ 4 bins & 34.0 & \textbf{3.7} & 187 & 53 & \textbf{29.2} & \textbf{4.4} & \textbf{282} & \textbf{83} & 53.7 & \textbf{2.5} & 130 & \textbf{54} \\
Ours w/ 8 bins  & \textbf{34.2} & 4.0 & 179 & 53 & 24.3 & 4.5 & 296 & 91 & \textbf{53.8} & 3.0 & 138 & 58 \\
Ours w/ 16 bins & 32.7 & 4.0 & 182 & 54 & 27.2 & \textbf{4.4} & 309 & 94 & 52.5 & 3.0 & \textbf{129} & \textbf{54} \\
Ours w/ 32 bins & 32.7 & 4.1 & \textbf{171} & \textbf{51} & 29.0 & 4.5 & 305 & 90 & 53.7 & 3.1 & 133 & 56 \\
\bottomrule
\end{tabular}%
}
\end{table*}

\begin{table*}[t]
\caption{\textbf{Ablation of the denoising network architecture.}
The proposed architecture achieves the best trade-off between pose forecasting and interaction localization performance.}
\label{tab:ablation-backbones}
\centering
\resizebox{0.9\textwidth}{!}{%
\begin{tabular}{lcccccccccccc}
\toprule
& \multicolumn{4}{c}{Cooking} & \multicolumn{4}{c}{Bike Repair} & \multicolumn{4}{c}{Health} \\
\cmidrule(lr){2-5} \cmidrule(lr){6-9} \cmidrule(lr){10-13}
& PR $\uparrow$ & Ch $\downarrow$ & M $\downarrow$ & PA $\downarrow$
& PR $\uparrow$ & Ch $\downarrow$ & M $\downarrow$ & PA $\downarrow$
& PR $\uparrow$ & Ch $\downarrow$ & M $\downarrow$ & PA $\downarrow$ \\
\midrule
Skeleton GNN & 34.1 & 4.1 & 192 & \textbf{51} & 25.6 & 4.5 & 302 & 88 & \textbf{54.7}& 2.7 & 144 & 56 \\
Joint Transformer & \textbf{34.7} & 4.1 & 196 & 56 & 26.5 & 4.9 & 333 & 90 & 53.6 & 2.9 & 144 & 61 \\
\rowcolor{oursbg} Residual FFN (ours)  & 34.0 & \textbf{3.7}& \textbf{187} & 53 & \textbf{29.2} & \textbf{4.4} & \textbf{282} & \textbf{83} & 53.7 & \textbf{2.5} & \textbf{130} & \textbf{54} \\
\bottomrule
\end{tabular}%
}
\end{table*}

\begin{table*}[t]
\caption{\textbf{Ablation of diffusion conditioning strategies.}
Comparison of different mechanisms for conditioning pose diffusion on the queried interaction. Our FiLM-based interaction conditioning provides the best overall trade-off between interaction location and pose forecasting.}
\label{tab:ablation-conditioning}
\centering
\resizebox{0.9\textwidth}{!}{%
\begin{tabular}{lcccccccccccc}
\toprule
& \multicolumn{4}{c}{Cooking} & \multicolumn{4}{c}{Bike Repair} & \multicolumn{4}{c}{Health} \\
\cmidrule(lr){2-5} \cmidrule(lr){6-9} \cmidrule(lr){10-13}
& PR $\uparrow$ & Ch $\downarrow$ & M $\downarrow$ & PA $\downarrow$
& PR $\uparrow$ & Ch $\downarrow$ & M $\downarrow$ & PA $\downarrow$
& PR $\uparrow$ & Ch $\downarrow$ & M $\downarrow$ & PA $\downarrow$ \\
\midrule
Concatenation & 33.9 & 4.5 & \textbf{181} & \textbf{53} & 24.3 & 6.4 & 310 & 89 & \textbf{53.7} & 2.6 & 131 & 55 \\
Cross-attention  & 33.2 & 4.2 & 197 & \textbf{53} & 27.6 & 4.5 & 328 & 95 & 53.1 & 2.7 & \textbf{126} & \textbf{54} \\
\rowcolor{oursbg} Modulation (ours)          & \textbf{34.0} & \textbf{3.7} & 187 & \textbf{53} & \textbf{29.2} & \textbf{4.4} & \textbf{282} & \textbf{83} & \textbf{53.7} & \textbf{2.5} & 130 & \textbf{54} \\
\bottomrule
\end{tabular}%
}
\end{table*}

\begin{figure*}[tb]
    \centering
    \begin{subfigure}[t]{0.49\linewidth}
        \centering
        \includegraphics[width=\linewidth]{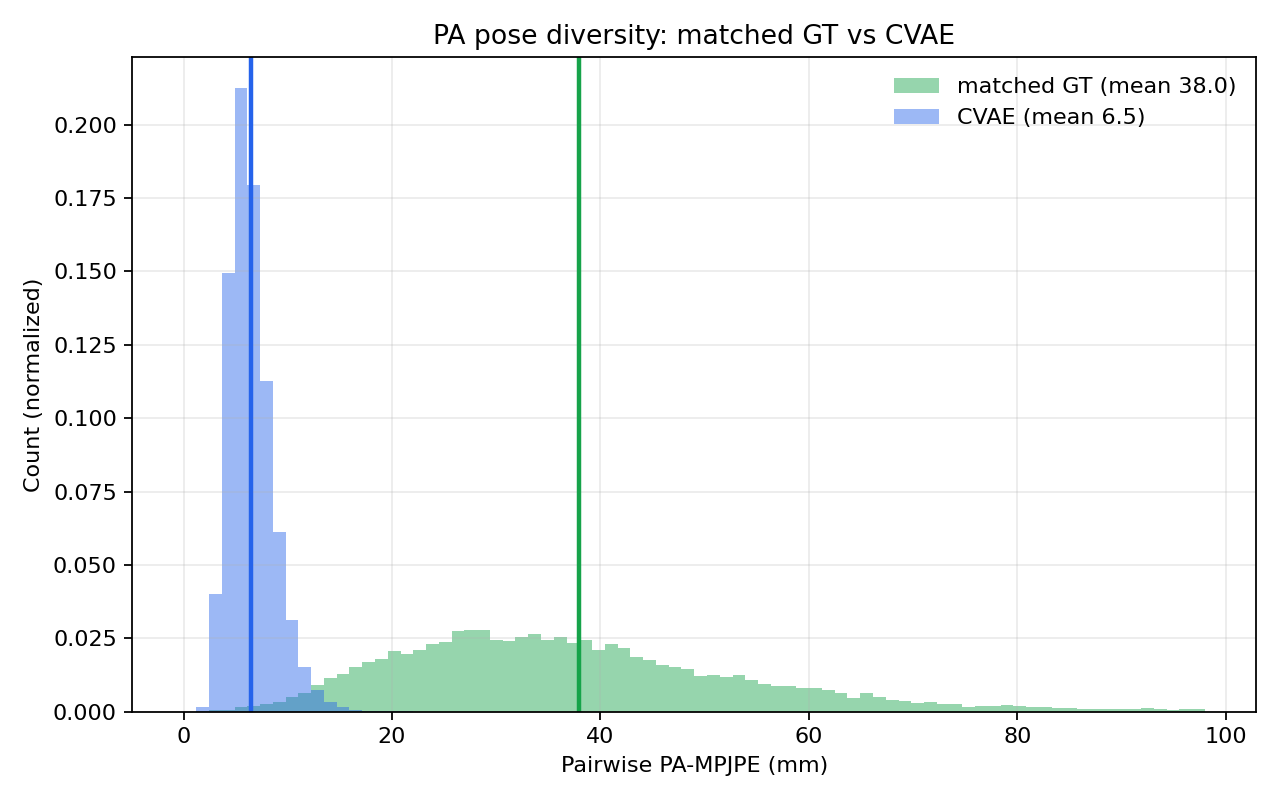}
        \caption{Pairwise PA-MPJPE distributions for ground-truth and CVAE-generated poses.}
        \label{fig:cvae}
    \end{subfigure}
    \hfill
    \begin{subfigure}[t]{0.49\linewidth}
        \centering
        \includegraphics[width=\linewidth]{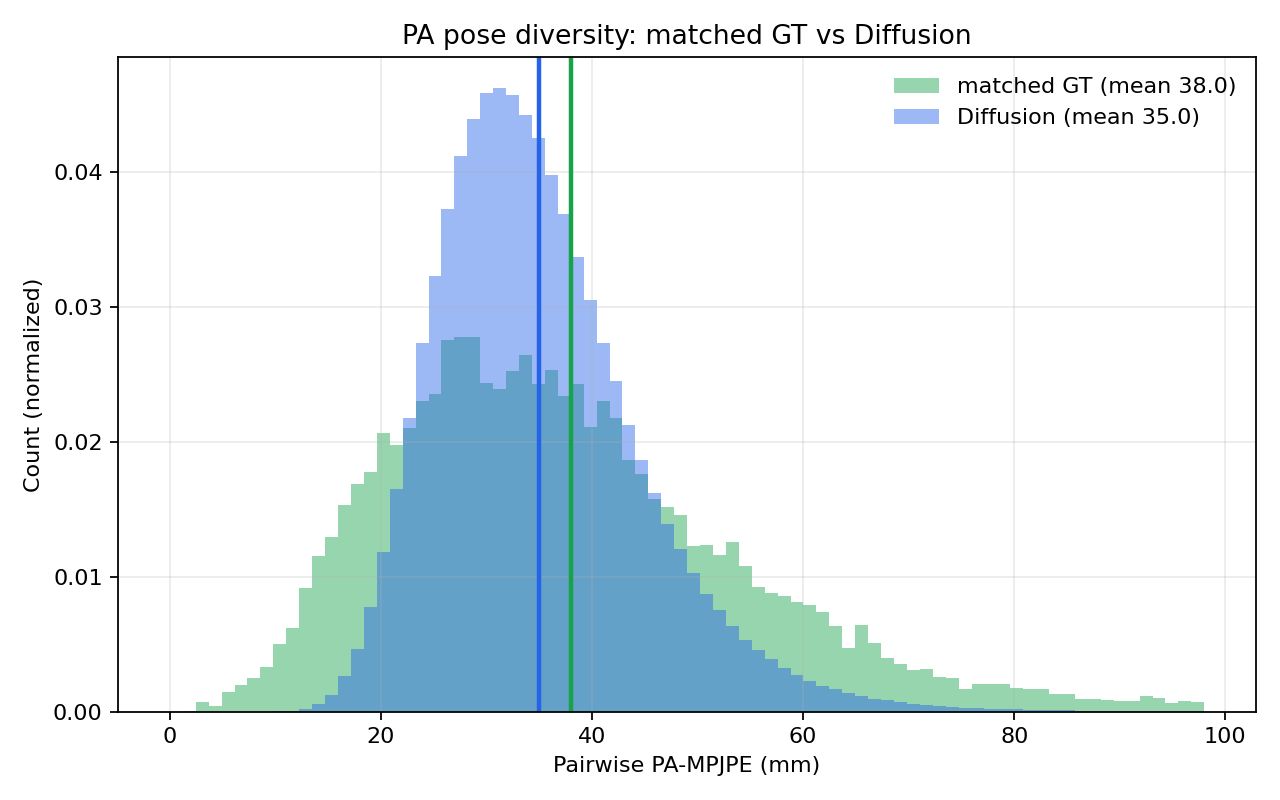}
        \caption{Pairwise PA-MPJPE distributions for ground-truth and diffusion-generated poses.}
        \label{fig:diffusion}
    \end{subfigure}
    \caption{\textbf{Pose diversity comparison on the Health scenario.}
    Distribution of pairwise PA-MPJPE among ground-truth poses and poses generated by the CVAE and diffusion models for the same queried interaction locations. The horizontal axis shows pairwise PA-MPJPE, while the vertical axis reports the normalized frequency. Distributions concentrated near zero indicate low pose diversity.}
    \label{fig:diffusion-vs-cvae}
\end{figure*}

\paragraph{Predicted-Location Encoding}
Predicted voxel probabilities are reshaped into a $16\times16\times16$ grid and processed by three $3\times3\times3$ convolutional layers. The layers use $16$, $32$, and $64$ channels, respectively. Each convolution is followed by GELU activation. 
Global average pooling, Layer Normalization, and a linear projection are applied to produce a $512$-dimensional location representation used to condition the diffusion model. 

\paragraph{Location-Conditioned Pose Diffusion}
The diffusion model predicts the $6$-D rotations of the SMPL global orientation and $23$ body joints, represented as a $144$-dimensional vector. 
For pose diffusion we use $6$-D rotations for a more compact prediction space that stabilizes regression with respect to $9$-D rotations.
The noisy pose is projected to the $512$-dimensional hidden space and processed by $4$ residual denoising blocks. In each block, the pose feature cross-attends to the complete sequence of encoded multimodal tokens using $8$ attention heads.
The diffusion timestep, the query location, and the predicted contact map condition each block through FiLM.
Each block applies an FFN with hidden dimension $1024$, SiLU activation, and dropout $0.1$. A final Layer Normalization and linear layer predict the added noise. We use a cosine noise schedule with $100$ training steps and $50$ sampling steps.

\subsection{Loss Functions}

\paragraph{Interaction location prediction}
As described in the main paper, the interaction objective combines weighted binary cross-entropy and reachability regularization:
\begin{equation}
\mathcal{L}_{\mathrm{interaction}} =
\mathcal{L}_{\mathrm{BCE}} +
\beta\mathcal{L}_{\mathrm{reach}},
\end{equation}
with $\beta=0.01$ and a positive-class BCE weight of $w_+=20$.
We further investigate this formulation through ablations on the BCE weighting, the contribution of the reachability loss, and the relative weighting of the two objectives, as reported in Sec.~\ref{sec:loss-ablations}.

\paragraph{Interaction pose prediction}
Let $\mathbf{x}_0\in\mathbb{R}^{144}$ denote the ground-truth pose, represented by the 6-D rotations of 24 joints, including the global orientation.
At diffusion timestep $t$, noise $\boldsymbol{\epsilon}$ is added to obtain $\mathbf{x}_t$.
The denoiser $\boldsymbol{\epsilon}_\theta$ is conditioned on the conditioning vector
$\mathbf{c}^{\mathrm{pose}}_k$ and cross-attends to the multimodal encoder tokens $\mathbf{M}$.
It is trained with the noise prediction objective:
\begin{equation}
\mathcal{L}_{\mathrm{mse}} =
\mathbb{E}_{t,\boldsymbol{\epsilon}}
\left\|
\boldsymbol{\epsilon} -
\boldsymbol{\epsilon}_\theta(\mathbf{x}_t,t,\mathbf{c}^{\mathrm{pose}}_k,\mathbf{M})
\right\|_2^2.
\end{equation}
We additionally supervise the estimated clean pose $\hat{\mathbf{x}}_0$ through its joint rotation matrices $\hat{\mathbf{R}}_j$ and pelvis-relative SMPL keypoints $\hat{\mathbf{J}}_i$.
The overall pose objective is
\begin{equation}
\mathcal{L}_{\mathrm{pose}} =
\lambda_{\mathrm{mse}}\mathcal{L}_{\mathrm{mse}}
+ \sum_{j}\|\hat{\mathbf{R}}_j-\mathbf{R}_j\|_F^2
+ \sum_{i}\|\hat{\mathbf{J}}_i-\mathbf{J}_i\|_1,
\end{equation}
where $\lambda_{\mathrm{mse}}=0.5$.

\subsection{Training Details}

We train all models for 20 epochs with a batch size of 2 using AdamW (weight decay $0.01$). The modality encoders use a learning rate
of $5 \times 10^{-6}$, the pose diffusion model $3 \times 10^{-5}$, and the remaining modules (multimodal encoder, interaction decoder and heads) $5 \times 10^{-5}$. Training begins with a pose-only warm-up lasting $10\%$ of the total optimization steps, followed by a transition stage lasting an additional $5\%$ of the steps.

All experiments were conducted on one NVIDIA RTX PRO 6000 GPU with 96\,GB of memory. The software environment uses Python 3.10, PyTorch 2.7.1 with CUDA 12.8, and Hugging Face Transformers 4.41.2. All experiments used the default Hugging Face Trainer random seed ($42$).

\section{Additional Ablation Studies}

\subsection{Full Results for Temporal Granularity Ablation}
Table~\ref{tab:ablation-bins-full} reports the complete interaction location and pose forecasting results for different numbers of future intervals. Overall, considering four future bins achieves the best overall balance across scenarios and metrics.

\subsection{Pose Diffusion}

\paragraph{Denoising network}
Our final architecture employs residual feed-forward blocks with cross-attention to the shared multimodal encoder representation. We compare this design against denoising networks based on graph neural network (GNN) and Transformer blocks while keeping the remaining components unchanged. As shown in Table~\ref{tab:ablation-backbones}, the proposed architecture consistently achieves the best overall pose forecasting accuracy across the three scenarios, while both alternatives yield higher prediction errors in most cases.

\paragraph{Conditioning strategy}
We further compare different mechanisms for conditioning the diffusion model on the queried interaction. Our final model combines FiLM conditioning for the interaction embedding and diffusion timestep with cross-attention to the multimodal encoder features. We compare this design against two alternatives: (i) interaction global conditioning, where the interaction embedding is concatenated only to the input of the denoising network, and (ii) interaction conditioning through cross-attention. As shown in Table~\ref{tab:ablation-conditioning}, the proposed FiLM-based conditioning achieves the best trade-off across scenarios while remaining computationally lightweight.

\begin{table*}[tb]
\caption{\textbf{Effect of the number of pose samples.} MPJPE (M) and PA-MPJPE (PA) in mm of the best of $N_{\mathrm{s}}$ samples. \fiction~is our reproduction with Omnivore features, temporal-bin supervision, and past interactions.}
\label{tab:num-samples-supp}
\centering
\resizebox{\textwidth}{!}{%
\begin{tabular}{c cc cc cc cc cc cc}
\toprule
& \multicolumn{4}{c}{Cooking} & \multicolumn{4}{c}{Bike Repair} & \multicolumn{4}{c}{Health} \\
\cmidrule(lr){2-5} \cmidrule(lr){6-9} \cmidrule(lr){10-13}
& \multicolumn{2}{c}{M $\downarrow$} & \multicolumn{2}{c}{PA $\downarrow$}
& \multicolumn{2}{c}{M $\downarrow$} & \multicolumn{2}{c}{PA $\downarrow$}
& \multicolumn{2}{c}{M $\downarrow$} & \multicolumn{2}{c}{PA $\downarrow$} \\
\cmidrule(lr){2-3} \cmidrule(lr){4-5} \cmidrule(lr){6-7} \cmidrule(lr){8-9} \cmidrule(lr){10-11} \cmidrule(lr){12-13}
$N_{\mathrm{s}}$ & \fiction{} & \method & \fiction{} & \method & \fiction{} & \method & \fiction & \method & \fiction & \method & \fiction & \method \\
\midrule
1  & 294 & \textbf{250} & \textbf{61} & 63          & 418 & \textbf{359} & 108 & \textbf{105} & 205 & \textbf{152} & 72 & \textbf{61} \\
5  & 283 & \textbf{187} & 60          & \textbf{53} & 403 & \textbf{282} & 104 & \textbf{83}  & 198 & \textbf{130} & 71 & \textbf{54} \\
10 & 279 & \textbf{169} & 60          & \textbf{50} & 399 & \textbf{260} & 103 & \textbf{81}  & 196 & \textbf{124} & 70 & \textbf{52} \\
20 & 276 & \textbf{155} & 59          & \textbf{48} & 393 & \textbf{242} & 101 & \textbf{77}  & 194 & \textbf{118} & 69 & \textbf{50} \\
50 & 272 & \textbf{139} & 59          & \textbf{45} & 389 & \textbf{220} & 100 & \textbf{73}  & 192 & \textbf{112} & 69 & \textbf{47} \\
\bottomrule
\end{tabular}%
}
\end{table*}

\begin{table*}[tb]
\caption{\textbf{Effect of input modalities.} Each row removes one modality from the full model while keeping all other components unchanged.}
\label{tab:ablation-modalities}
\centering
\resizebox{0.9\textwidth}{!}{%
\begin{tabular}{lcccccccccccc}
\toprule
& \multicolumn{4}{c}{Cooking} & \multicolumn{4}{c}{Bike Repair} & \multicolumn{4}{c}{Health} \\
\cmidrule(lr){2-5} \cmidrule(lr){6-9} \cmidrule(lr){10-13}
& PR $\uparrow$ & Ch $\downarrow$ & M $\downarrow$ & PA $\downarrow$
& PR $\uparrow$ & Ch $\downarrow$ & M $\downarrow$ & PA $\downarrow$
& PR $\uparrow$ & Ch $\downarrow$ & M $\downarrow$ & PA $\downarrow$ \\
\midrule
w/o video  & 33.8 & 4.0  & 189 & \textbf{52} & 28.6  & 4.7   & 308 & 85 & 53.5 & 3.1 & \textbf{128}  & 55 \\
w/o 3D environment & 32.9          & 4.0             & 194           & 53              & 26.6          & 4.9             & 284            & 89             & 53.5          & \textbf{2.5}             & 130           & 55             \\
w/o human pose     & 33.5          & 4.0             & 195            & 53              & 25.4          & 4.5             & 292            & 89              & 53.0          & 2.8             & 136            & 62              \\
w/o trajectory     & 31.7          & 4.9             & 254            & 55              & 21.9          & 6.3             & 426            & 88              & 51.0          & 6.1             & 175            & 55              \\
\rowcolor{oursbg} All inputs (ours) & \textbf{34.0} & \textbf{3.7} & \textbf{187} & 53 & \textbf{29.2} & \textbf{4.4} & \textbf{282} & \textbf{83} & \textbf{53.7} & \textbf{2.5} & 130 & \textbf{54} \\
\bottomrule
\end{tabular}%
}
\end{table*}

\begin{table}[tb]
\caption{\textbf{Impact of positive-class weighting on future interaction localization.}}
\label{tab:ablation-bce-weight}
\centering
\resizebox{0.9\columnwidth}{!}{%
\begin{tabular}{ccccccc}
\toprule
& \multicolumn{2}{c}{Cooking} & \multicolumn{2}{c}{Bike Repair} & \multicolumn{2}{c}{Health} \\
\cmidrule(lr){2-3} \cmidrule(lr){4-5} \cmidrule(lr){6-7}
$w_+$ & PR $\uparrow$ & Ch $\downarrow$ & PR $\uparrow$ & Ch $\downarrow$ & PR $\uparrow$ & Ch $\downarrow$ \\
\midrule
1  & 32.0 & 4.4 & 20.8  & 5.6 & 48.3  & 3.1 \\
400 & 33.1 & 6.1 & 23.7 & 5.9 & 51.7 & 2.8 \\
\rowcolor{oursbg} 20 & \textbf{34.0} & \textbf{3.7} & \textbf{29.2} & \textbf{4.4} & \textbf{53.7} & \textbf{2.5} \\
\bottomrule
\end{tabular}%
}
\end{table}

\begin{table*}[tb]
\centering
\caption{\textbf{Ablation of the reachability loss.} Comparison of different reachability losses and weights. Our sampled-contact formulation with $\beta=0.01$ achieves the best overall trade-off between interaction localization and pose accuracy.}
\label{tab:ablation-reachability-loss}
\resizebox{\textwidth}{!}{%
\begin{tabular}{lc cccc cccc cccc}
\toprule
& & \multicolumn{4}{c}{Cooking} & \multicolumn{4}{c}{Bike Repair} & \multicolumn{4}{c}{Health} \\
\cmidrule(lr){3-6} \cmidrule(lr){7-10} \cmidrule(lr){11-14}
 & $\beta$ & PR $\uparrow$ & Ch $\downarrow$ & M $\downarrow$ & PA $\downarrow$
& PR $\uparrow$ & Ch $\downarrow$ & M $\downarrow$ & PA $\downarrow$
& PR $\uparrow$ & Ch $\downarrow$ & M $\downarrow$ & PA $\downarrow$ \\
\midrule
\multicolumn{2}{l}{No reachability loss} & 31.5 & 4.5 & 191 & \textbf{53} & 24.8 & 5.4 & 293 & 84 & 49.4 & 3.8 & 135 & 56 \\
\midrule
Nearest contact & 0.01 & \textbf{34.3} & 3.9 & \textbf{179} & \textbf{53} & 25.0 & 5.6 & 294 & 89 & 53.4 & 3.1 & 132 & 56 \\
                & 0.1  & 32.7 & 4.0 & 181 & 54 & 25.8 & \textbf{4.4} & 288 & 89 & \textbf{54.5} & 2.6 & 135 & 58 \\
\midrule
\rowcolor{oursbg} Sampled contact (ours) & 0.01 & 34.0 & \textbf{3.7} & 187 & \textbf{53} & \textbf{29.2} & \textbf{4.4} & \textbf{282} & \textbf{83} & 53.7 & \textbf{2.5} & \textbf{130} & \textbf{54} \\
                & 0.1  & 28.9 & 4.1 & \textbf{179} & 54 & 25.4 & 4.5 & 294 & 85 & 53.0 & 3.0 & \textbf{130} & 57 \\
\bottomrule
\end{tabular}%
}
\end{table*}

\begin{table*}[tb]
\caption{\textbf{Impact of phased training.}
Comparison between the proposed phased optimization schedule and joint training from the beginning. The phased schedule improves interaction localization and pose forecasting across all scenarios.}
\label{tab:ablation-phased-training}
\centering
\resizebox{0.9\textwidth}{!}{%
\begin{tabular}{lcccccccccccc}
\toprule
& \multicolumn{4}{c}{Cooking} & \multicolumn{4}{c}{Bike Repair} & \multicolumn{4}{c}{Health} \\
\cmidrule(lr){2-5} \cmidrule(lr){6-9} \cmidrule(lr){10-13}
& PR $\uparrow$ & Ch $\downarrow$ & M $\downarrow$ & PA $\downarrow$
& PR $\uparrow$ & Ch $\downarrow$ & M $\downarrow$ & PA $\downarrow$
& PR $\uparrow$ & Ch $\downarrow$ & M $\downarrow$ & PA $\downarrow$ \\
\midrule
w/o phased training & 33.0 & 4.7 & 203 & 55 & 26.8 & 5.9  & 310 & 89  & 50.3   & 3.7   & 139     & 56     \\
\rowcolor{oursbg} w/ phased training & \textbf{34.0} & \textbf{3.7} & \textbf{187} & \textbf{53} & \textbf{29.2} & \textbf{4.4} & \textbf{282} & \textbf{83} & \textbf{53.7} & \textbf{2.5} & \textbf{130} & \textbf{54} \\
\bottomrule
\end{tabular}%
}
\end{table*}


\paragraph{Diversity analysis}
Figure~\ref{fig:diffusion-vs-cvae} compares the pose diversity produced by the CVAE (Fig.~\ref{fig:cvae}) and our diffusion model (Fig.~\ref{fig:diffusion}) on the Health scenario. For each queried interaction location, we compute pairwise PA-MPJPE among the predicted poses and compare the resulting distribution with that of the corresponding ground-truth poses.
The CVAE produces highly similar poses, with a mean pairwise PA-MPJPE of only 6.5\,mm, compared with 38.0\,mm for the ground-truth poses. On the other hand, the diffusion model reaches a mean pairwise PA-MPJPE of 35.0\,mm and produces a distribution that more closely matches the ground-truth one.
These results show that the diffusion model provides a better balance between accuracy and sample diversity.

\paragraph{Number of pose samples}
Table~\ref{tab:num-samples-supp} evaluates pose accuracy as the number of samples $N_{\mathrm{s}}$ increases. \method~consistently outperforms \fiction~\cite{Ashutosh_2025_CVPR} in MPJPE, with larger gains for more samples, reflecting the greater diversity of diffusion-generated poses compared to the CVAE. On Bike Repair and Health, a single \method~sample even outperforms the best of 50 \fiction~samples.
The only exception is PA-MPJPE on Cooking at $N_{\mathrm{s}}{=}1$, where a single diffusion sample may deviate from the ground-truth posture, while \fiction~tends to predict an average pose.
From $N_{\mathrm{s}}{=}5$ onward, \method~outperforms \fiction~on both metrics across all domains.

\subsection{Effect of Input Modalities}
Table~\ref{tab:ablation-modalities} evaluates the contribution of each input modality by removing it from the full model while keeping the remaining architecture unchanged. 
Excluding any modality generally degrades performance, with the largest drop observed when excluding the actor's trajectory, highlighting the importance of recent motion for interaction forecasting. Body pose and egocentric video features also provide complementary information, while the impact of removing the semantic 3D environment is less pronounced, as the model still receives spatial cues from the observed trajectory and past interactions, and conditions pose prediction on the predicted interaction locations.
Overall, the results show that \method~benefits from combining all four modalities.

\subsection{Loss Functions Ablations}
\label{sec:loss-ablations}

\paragraph{BCE Weight}
Interaction localization is highly imbalanced, with approximately $400$ negative voxels per positive voxel. We compare unweighted BCE ($w_+=1$), weighting by the class imbalance ratio ($w_+=400$), and its square root ($w_+=20$). As shown in Table~\ref{tab:ablation-bce-weight}, square-root weighting achieves the best PR-AUC and Chamfer distance across all three scenarios.

\paragraph{Reachability loss}
The reachability loss encourages spatially coherent interaction predictions by penalizing probability mass according to its distance from a ground-truth interaction location.
As target, we use the contact sampled at each training iteration to supervise the pose prediction, so that both tasks are trained on the same interaction instance.
As shown in Table~\ref{tab:ablation-reachability-loss}, the reachability loss improves interaction localization in all scenarios compared to training without it, and using a moderate weight ($\beta=0.01$) yields better results than a larger weight ($\beta=0.1$), suggesting that the reachability loss is most effective as a mild regularizer that promotes spatial coherence without overly constraining interaction localization.
We also show results where the reachability loss uses the distance to the nearest ground-truth contact. This target also improves over training without the loss, but it does not consistently improve over \method.
Compared to the distance to the nearest ground-truth contact, our sampled-contact formulation achieves the best overall trade-off between interaction localization and pose accuracy, while explicitly coupling the supervision of the two tasks.

\subsection{Impact of Phased Training Schedule}
Table~\ref{tab:ablation-phased-training} evaluates the effect of the phased optimization strategy described in the main paper. 
Removing the pose-only warm-up and the gradual introduction of the interaction loss degrades performance across all three scenarios. This suggests that directly optimizing both objectives from the beginning leads to less effective shared representations due to their different convergence rates. Specifically, the faster-converging interaction location prediction objective may dominate the shared encoder, limiting pose learning and, in turn, depriving localization of complementary pose supervision. The proposed phased schedule mitigates this imbalance and improves both tasks.

\begin{table*}[t]
\caption{\textbf{Temporal interaction localization restricted to non-empty bins on the full test set.}}
\label{tab:temporal-full}
\centering
\resizebox{\textwidth}{!}{%
\begin{tabular}{lcc cccc cccc cccc}
\toprule
& & & \multicolumn{4}{c}{Cooking} & \multicolumn{4}{c}{Bike Repair} & \multicolumn{4}{c}{Health} \\
\cmidrule(lr){4-7} \cmidrule(lr){8-11} \cmidrule(lr){12-15}
Method & Time & $\mathbf{X}^{\mathrm{o}}$
& Top-1 & Top-5 & $\leq$1 vox & $\leq$2 vox
& Top-1 & Top-5 & $\leq$1 vox & $\leq$2 vox
& Top-1 & Top-5 & $\leq$1 vox & $\leq$2 vox \\
\midrule
Activity Prior &  &  & 2.1 & 9.9 & 4.8 & 17.0 & 0.0 & 1.2 & 0.0 & 0.0 & 0.0 & 0.0 & 0.0 & 0.0 \\
Activity-Time Prior &  &  & 2.1 & 14.0 & 4.8 & 17.0 & 0.0 & 1.2 & 5.4 & 7.9 & 0.0 & 0.2 & 0.4 & 1.8 \\
Scene Prior &  &  & 10.0 & 23.8 & 37.6 & 56.6 & 0.0 & 2.0 & 1.8 & 12.8 & 0.0 & 0.5 & 0.6 & 6.7 \\
Scene-Time Prior &  &  & 9.5 & 25.8 & 33.7 & 51.7 & 0.7 & 3.5 & 6.3 & 22.5 & 0.0 & 0.5 & 0.4 & 6.7 \\
\midrule
\fiction{}~\cite{Ashutosh_2025_CVPR} & \xmark & \xmark & 6.9 & 25.7 & 28.1 & 48.0 & 0.1 & 12.6 & 12.2 & 34.0 & 0.7 & 10.9 & 5.2 & 16.0 \\
\fiction{}~\cite{Ashutosh_2025_CVPR} & \cmark & \xmark & 4.7 & 22.7 & 22.2 & 49.4 & 1.6 & 9.4 & 9.8 & 26.8 & 1.0 & 10.0 & 8.5 & 21.9 \\
\fiction{}~\cite{Ashutosh_2025_CVPR} & \cmark & \cmark & 8.0 & 24.3 & 29.1 & 58.0 & 1.0 & 6.7 & 10.2 & 29.4 & 1.9 & 7.4 & 7.7 & 16.9 \\
\method{} & \cmark & \xmark & \underline{17.4} & \underline{49.5} & \underline{55.6} & \textbf{87.2} & \underline{12.1} & \underline{35.7} & \underline{39.7} & \underline{75.9} & \underline{44.7} & \underline{74.1} & \underline{74.4} & \textbf{95.7} \\
\rowcolor{oursbg}
\method{} (Ours) & \cmark & \cmark & \textbf{35.5} & \textbf{69.2} & \textbf{69.1} & \underline{87.0} & \textbf{19.5} & \textbf{46.0} & \textbf{49.3} & \textbf{77.9} & \textbf{62.0} & \textbf{84.1} & \textbf{84.9} & \underline{93.3} \\
\bottomrule
\end{tabular}%
}
\end{table*}

\begin{table*}[t]
\caption{\textbf{Temporal interaction localization including empty bins on the subset of test scenes shared with the training set.}}
\label{tab:temporal-empty-subset}
\centering
\resizebox{\textwidth}{!}{%
\begin{tabular}{lcc cccc cccc cccc}
\toprule
& & & \multicolumn{4}{c}{Cooking} & \multicolumn{4}{c}{Bike Repair} & \multicolumn{4}{c}{Health} \\
\cmidrule(lr){4-7} \cmidrule(lr){8-11} \cmidrule(lr){12-15}
Method & Time & $\mathbf{X}^{\mathrm{o}}$
& Top-1 & Top-5 & $\leq$1 vox & $\leq$2 vox
& Top-1 & Top-5 & $\leq$1 vox & $\leq$2 vox
& Top-1 & Top-5 & $\leq$1 vox & $\leq$2 vox \\
\midrule
Activity Prior &  &  & 2.3 & 10.9 & 4.6 & 17.4 & 0.0 & 1.2 & 0.0 & 0.0 & 0.0 & 0.0 & 0.0 & 0.0 \\
Activity-Time Prior &  &  & 2.3 & 15.4 & 4.6 & 17.4 & 0.0 & 1.2 & 5.2 & 7.5 & 0.0 & 0.2 & 0.4 & 1.7 \\
Scene Prior &  &  & 11.1 & 26.3 & 41.0 & 61.3 & 0.0 & 1.9 & 1.8 & 12.3 & 0.0 & 0.5 & 0.6 & 6.3 \\
Scene-Time Prior &  &  & 10.5 & 28.5 & 36.7 & 55.9 & 0.6 & 3.4 & 6.1 & 21.5 & 0.0 & 0.5 & 0.4 & 6.3 \\
\midrule
\fiction{}~\cite{Ashutosh_2025_CVPR} & \xmark & \xmark & 6.4 & 24.3 & 27.3 & 45.0 & 11.8 & 11.8 & 11.8 & 11.8 & 3.8 & 6.9 & 5.6 & 12.2 \\
\fiction{}~\cite{Ashutosh_2025_CVPR} & \cmark & \xmark & 2.7 & 7.8 & 7.1 & 13.5 & 11.7 & 12.0 & 11.7 & 12.0 & 5.5 & 6.9 & 6.4 & 9.2 \\
\fiction{}~\cite{Ashutosh_2025_CVPR} & \cmark & \cmark & 6.4 & 13.6 & 14.8 & 22.7 & 11.7 & 12.8 & 12.0 & 13.2 & 5.3 & 5.8 & 5.9 & 7.3 \\
\method{} & \cmark & \xmark & \underline{17.9} & \underline{49.6} & \underline{53.6} & \underline{85.3} & \underline{12.0} & \underline{32.0} & \underline{35.2} & \underline{65.0} & \underline{41.7} & \underline{69.0} & \underline{68.6} & \textbf{88.2} \\
\rowcolor{oursbg}
\method{} (Ours) & \cmark & \cmark & \textbf{35.2} & \textbf{68.3} & \textbf{67.8} & \textbf{85.5} & \textbf{18.5} & \textbf{40.7} & \textbf{43.5} & \textbf{67.5} & \textbf{58.3} & \textbf{77.2} & \textbf{77.0} & \underline{81.8} \\
\bottomrule
\end{tabular}%
}
\end{table*}

\begin{table}[tb]
\caption{\textbf{Results on Coherent4D.} Location errors (ADE, 90th percentile of the per-sample ADE, FDE) and PA-MPJPE (PA) in mm of the best of 5 pose samples, with the pose queried at the predicted location. \fiction~results from~\cite{chu2026continuous}.}
\label{tab:coherent4d}
\centering
\resizebox{\columnwidth}{!}{%
\begin{tabular}{l ccc c}
\toprule
Method & ADE $\downarrow$ & ADE90 $\downarrow$ & FDE $\downarrow$ & PA (pred.) $\downarrow$\\
\midrule
\multicolumn{5}{l}{\textit{Cooking}} \\
\fiction~\cite{chu2026continuous} & 100.6 & 184.6 & 107.1 & 46.3\\
HIGFlow~\cite{chu2026continuous} & 93.5 & 178.2 & 104.3 & \textbf{45.6}\\
\rowcolor{oursbg} \method & \textbf{85.6} & \textbf{163.2} & \textbf{99.9} & 46.7\\
\midrule
\multicolumn{5}{l}{\textit{Bike Repair}} \\
\fiction~\cite{chu2026continuous} & 88.6 & 143.2 & 98.6 & 85.9 \\
HIGFlow~\cite{chu2026continuous} & 80.9 & 131.9 & 93.8 & 82.3\\
\rowcolor{oursbg} \method & \textbf{75.4} & \textbf{124.5} & \textbf{88.1} & \textbf{79.1}\\
\midrule
\multicolumn{5}{l}{\textit{Health}} \\
\fiction~\cite{chu2026continuous} & 40.3 & 62.6 & 40.6 & 49.7\\
HIGFlow~\cite{chu2026continuous} & 40.2 & 59.5 & 41.4 & 47.0\\
\rowcolor{oursbg} \method & \textbf{37.6} & \textbf{55.8}& \textbf{38.8} & \textbf{45.0}\\
\bottomrule
\end{tabular}%
}
\end{table}

\subsection{Further Results on Temporal Localization}
We extend the full-test-set evaluation in the main paper with two additional settings: (i) considering only temporal bins containing ground-truth contacts (Table~\ref{tab:temporal-full}), and (ii) including empty bins but restricting evaluation to scenes shared between training and test sets (Table~\ref{tab:temporal-empty-subset}), covering 87.7\%, 92.2\%, and 99.7\% of Cooking, Bike Repair, and Health samples, respectively.
When only bins with contacts are considered, localization is evaluated using the most confident voxel without thresholding. When empty bins are included, a contact is predicted only if the maximum voxel probability exceeds a threshold of $0.5$. 
\fiction~\cite{Ashutosh_2025_CVPR} without temporal supervision predict the same map for every bin, which we replicate across the bins. Scene priors require the scene to appear in the training set: on the full test set, samples from unseen scenes fall back to the corresponding activity prior.
\method{} consistently achieves the best Top-1, Top-5, and $\leq 1$~vox accuracy across all scenarios and settings, substantially outperforming the baselines (e.g., 62.0 vs. 1.9 Top-1 on Health for non-empty bins). Temporal supervision provides limited gains to \fiction, whereas past interactions considerably improve \method's localization accuracy (e.g., +17.3 Top-1 points on Health). \fiction~occasionally benefits from empty bins due to its low-confidence predictions, which often fall below the contact threshold.

\paragraph{Sensitivity to the empty-bin threshold}
Table~\ref{tab:threshold-sensitivity} evaluates thresholds from $0.1$ to $0.4$ on the full test set. Method rankings remain unchanged, with \method~leading in Top-1, Top-5, and $\leq 1$~vox accuracy across all scenarios. Its performance remains relatively stable due to confident predictions, while \fiction~is more sensitive to thresholding, frequently missing contacts at higher thresholds. On Bike Repair, its Top-1 accuracy reaches $11.8\%$ at $0.4$, exactly matching the proportion of empty bins in the test set, as all predictions fall below the threshold.

\begin{table*}[t]
\caption{\textbf{Sensitivity to the threshold for empty bins.}
Temporal interaction localization including empty bins on the full test set.
Priors predict a contact in every bin at any threshold and are omitted.}
\label{tab:threshold-sensitivity}
\centering
\resizebox{\textwidth}{!}{%
\begin{tabular}{lcc cccc cccc cccc}
\toprule
& & & \multicolumn{4}{c}{Cooking}
& \multicolumn{4}{c}{Bike Repair}
& \multicolumn{4}{c}{Health} \\
\cmidrule(lr){4-7} \cmidrule(lr){8-11} \cmidrule(lr){12-15}
Method & Time & $\mathbf{X}^{\mathrm{o}}$
& Top-1 & Top-5 & $\leq$1 vox & $\leq$2 vox
& Top-1 & Top-5 & $\leq$1 vox & $\leq$2 vox
& Top-1 & Top-5 & $\leq$1 vox & $\leq$2 vox \\
\midrule
\multicolumn{15}{l}{\textit{Threshold 0.1}} \\
\fiction{}~\cite{Ashutosh_2025_CVPR} & \xmark & \xmark
& 6.7 & 25.1 & 27.4 & 46.7
& 0.1 & 11.1 & 10.8 & 30.0
& 2.2 & 11.3 & 6.4 & 16.4 \\
\fiction{}~\cite{Ashutosh_2025_CVPR} & \cmark & \xmark
& 4.7 & 22.0 & 21.1 & 46.8
& 7.9 & 12.9 & 12.9 & 23.7
& 4.4 & 12.1 & 10.6 & 21.5 \\
\fiction{}~\cite{Ashutosh_2025_CVPR} & \cmark & \cmark
& 7.8 & 23.5 & 28.1 & 55.9
& 7.9 & 11.1 & 12.9 & 23.2
& 5.3 & 9.3 & 9.9 & 16.2 \\
\method{} & \cmark & \xmark
& \underline{17.0} & \underline{48.2} & \underline{54.2} & \textbf{84.9}
& \underline{11.7} & \underline{31.5} & \underline{35.0} & \underline{66.9}
& \underline{42.1} & \underline{69.9} & \underline{70.2} & \textbf{90.3} \\
\rowcolor{oursbg}
\method{} (Ours) & \cmark & \cmark
& \textbf{34.5} & \textbf{67.4} & \textbf{67.3} & \underline{84.7}
& \textbf{17.2} & \textbf{40.6} & \textbf{43.5} & \textbf{68.6}
& \textbf{58.8} & \textbf{79.0} & \textbf{78.8} & \underline{85.1} \\
\midrule
\multicolumn{15}{l}{\textit{Threshold 0.2}} \\
\fiction{}~\cite{Ashutosh_2025_CVPR} & \xmark & \xmark
& 6.7 & 25.1 & 27.2 & 46.6
& 6.1 & 12.9 & 10.5 & 16.7
& 2.6 & 11.0 & 6.2 & 15.9 \\
\fiction{}~\cite{Ashutosh_2025_CVPR} & \cmark & \xmark
& 4.9 & 20.1 & 19.0 & 40.5
& 9.7 & 12.4 & 11.3 & 16.8
& 4.9 & 10.0 & 8.6 & 17.1 \\
\fiction{}~\cite{Ashutosh_2025_CVPR} & \cmark & \cmark
& 7.6 & 22.0 & 24.4 & 47.1
& 11.2 & 13.0 & 14.8 & 18.4
& 5.4 & 7.5 & 8.1 & 11.5 \\
\method{} & \cmark & \xmark
& \underline{17.0} & \underline{48.2} & \underline{54.2} & \textbf{84.9}
& \underline{11.7} & \underline{31.5} & \underline{35.0} & \underline{66.9}
& \underline{42.1} & \underline{69.9} & \underline{70.2} & \textbf{90.3} \\
\rowcolor{oursbg}
\method{} (Ours) & \cmark & \cmark
& \textbf{34.5} & \textbf{67.4} & \textbf{67.3} & \underline{84.7}
& \textbf{17.2} & \textbf{40.6} & \textbf{43.5} & \textbf{68.6}
& \textbf{59.0} & \textbf{78.5} & \textbf{78.3} & \underline{84.0} \\
\midrule
\multicolumn{15}{l}{\textit{Threshold 0.3}} \\
\fiction{}~\cite{Ashutosh_2025_CVPR} & \xmark & \xmark
& 6.7 & 24.9 & 26.6 & 45.4
& 9.9 & 11.9 & 12.0 & 13.8
& 2.8 & 8.1 & 4.7 & 13.1 \\
\fiction{}~\cite{Ashutosh_2025_CVPR} & \cmark & \xmark
& 3.9 & 15.1 & 13.9 & 28.9
& 11.1 & 12.6 & 12.2 & 13.7
& 5.3 & 8.5 & 7.3 & 14.0 \\
\fiction{}~\cite{Ashutosh_2025_CVPR} & \cmark & \cmark
& 7.4 & 19.5 & 20.5 & 37.9
& 11.3 & 12.7 & 12.9 & 15.5
& 5.4 & 6.2 & 6.7 & 9.0 \\
\method{} & \cmark & \xmark
& \underline{17.0} & \underline{48.2} & \underline{54.2} & \textbf{84.9}
& \underline{11.7} & \underline{31.5} & \underline{35.0} & \underline{66.9}
& \underline{42.1} & \underline{69.8} & \underline{70.1} & \textbf{90.1} \\
\rowcolor{oursbg}
\method{} (Ours) & \cmark & \cmark
& \textbf{34.5} & \textbf{67.4} & \textbf{67.3} & \underline{84.7}
& \textbf{17.2} & \textbf{40.5} & \textbf{43.4} & \textbf{68.6}
& \textbf{58.7} & \textbf{78.0} & \textbf{77.8} & \underline{83.0} \\
\midrule
\multicolumn{15}{l}{\textit{Threshold 0.4}} \\
\fiction{}~\cite{Ashutosh_2025_CVPR} & \xmark & \xmark
& 6.6 & 24.5 & 26.2 & 44.2
& 11.8 & 11.8 & 11.8 & 11.8
& 3.2 & 8.1 & 5.1 & 12.8 \\
\fiction{}~\cite{Ashutosh_2025_CVPR} & \cmark & \xmark
& 3.3 & 10.3 & 9.7 & 19.1
& 11.6 & 12.2 & 11.8 & 12.4
& 5.3 & 7.5 & 6.7 & 10.9 \\
\fiction{}~\cite{Ashutosh_2025_CVPR} & \cmark & \cmark
& 6.7 & 16.0 & 17.2 & 28.9
& 11.7 & 12.9 & 12.5 & 14.1
& 5.2 & 5.9 & 6.1 & 7.9 \\
\method{} & \cmark & \xmark
& \underline{17.0} & \underline{48.2} & \underline{54.2} & \textbf{84.9}
& \underline{11.9} & \underline{31.7} & \underline{35.1} & \underline{66.7}
& \underline{42.0} & \underline{69.7} & \underline{69.4} & \textbf{89.3} \\
\rowcolor{oursbg}
\method{} (Ours) & \cmark & \cmark
& \textbf{34.5} & \textbf{67.4} & \textbf{67.2} & \underline{84.7}
& \textbf{17.4} & \textbf{40.7} & \textbf{43.5} & \textbf{68.4}
& \textbf{58.5} & \textbf{77.6} & \textbf{77.3} & \underline{82.4} \\
\bottomrule
\end{tabular}%
}
\end{table*}

\begin{table}[tb]
\caption{\textbf{Computational cost of inference.} Latency and GFLOPs per test sample for predicting the interaction map and generating $N_{\mathrm{s}}$ pose samples, measured on a single NVIDIA RTX PRO 6000 GPU.}
\label{tab:runtime}
\centering
\resizebox{\columnwidth}{!}{%
\begin{tabular}{c cc cc}
\toprule
& \multicolumn{2}{c}{\fiction~\cite{Ashutosh_2025_CVPR}} & \multicolumn{2}{c}{\method{}} \\
\cmidrule(lr){2-3} \cmidrule(lr){4-5}
$N_{\mathrm{s}}$ & Latency (ms) & GFLOPs & Latency (ms) & GFLOPs \\
\midrule
1  & 44.0 & 1,256 & 58.8  & 285    \\
5  & 44.2 & 1,256 & 87.0  & 1,376  \\
10 & 44.5 & 1,256 & 121.3 & 2,741  \\
20 & 45.0 & 1,256 & 213.3 & 5,470  \\
50 & 46.5 & 1,257 & 492.8 & 13,657 \\
\bottomrule
\end{tabular}%
}
\end{table}

\begin{figure}[t]
  \centering
  \includegraphics[width=0.9\columnwidth]{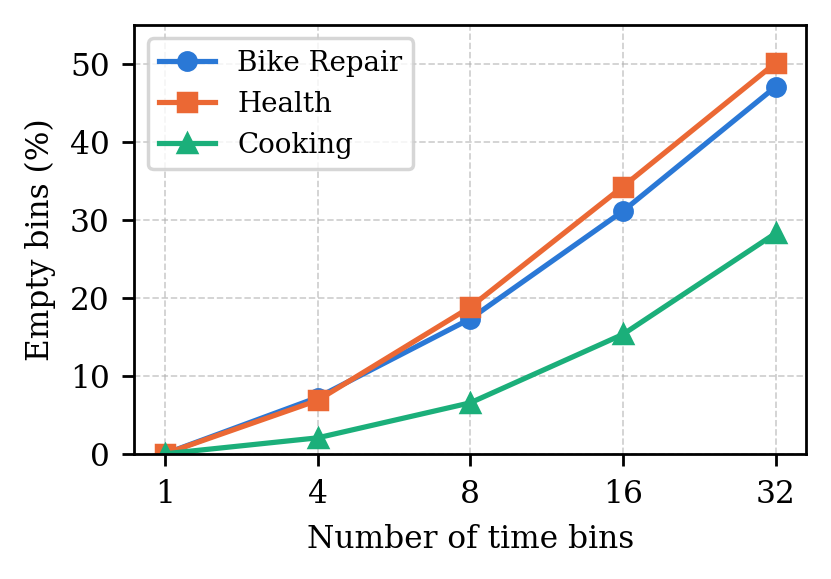}
  \caption{\textbf{Time-bin sparsity.} Fraction of empty time bins in the training labels for an increasing number of bins. Sparsity grows quickly with finer temporal resolution.}
\label{fig:bin-sparsity}
\end{figure}

\paragraph{Analysis on time-bin sparsity}
Figure~\ref{fig:bin-sparsity} shows how the fraction of empty bins increases with temporal resolution. With $K=4$, only 2.0\%, 7.2\%, and 6.8\% of training bins are empty for Cooking, Bike Repair, and Health, compared to 28.2\%, 47.0\%, and 50.1\% at $K=32$. Thus, finer temporal resolution increases label sparsity, contributing to lower empty-bin-aware localization accuracy.

\subsection{Generalization to Shorter-term Continuous Interaction Prediction}
To assess whether \method~generalizes to a different formulation of interaction forecasting, we evaluate it on the Coherent4D benchmark~\cite{chu2026continuous}, comparing it with HIGFlow, the method introduced with the dataset.
Built on Ego-Exo4D~\cite{grauman2024ego}, Coherent4D covers Cooking, Bike Repair, and Health, with 30\,s observations comprising egocentric video, past interactions and body poses, 3D object bounding boxes, and textual task descriptions.
The goal is to forecast the next $K$ interactions ($K{=}10$ for Cooking, $4$ for Bike Repair, and $5$ for Health), each represented by a continuous 3D right-hand location and the corresponding full-body pose. 
Unlike our temporal formulation, predicted interactions are ordered but are not grounded in a prediction time horizon, and locations are represented as continuous coordinates rather than voxel-wise probability distributions.

We adapt \method~to this formulation while retaining its core architecture and training procedure. 
Each future query predicts one interaction, and observed interactions are represented as 3D points paired with their corresponding body poses, as in~\cite{chu2026continuous}. A point regression head predicts continuous locations alongside the voxel classifier. For a more comparable input setting, we incorporate the benchmark's object bounding boxes as tokens (category embedding plus box center, orientation, and size) alongside the voxel scene tokens. For video, we use the same frozen V-JEPA~2.1 encoder as HIGFlow. The pose generator is unchanged, and at test time, it is conditioned on the voxel containing the regressed point. Unlike HIGFlow, 
our approach does not rely on a vision-language model or any textual description of the task.

As shown in Table~\ref{tab:coherent4d}, \method~achieves the best interaction localization across all three scenarios, outperforming HIGFlow in ADE, ADE90, and FDE, while achieving the lowest PA-MPJPE on Bike Repair and Health, and competitive results on Cooking. 
\method's geometric scene representation, with voxels and object boxes in the same 3D frame as the predicted points, provides spatial cues for future interaction prediction. Moreover, the point head predicts each interaction as an offset from the previously observed ones, exploiting the spatial proximity of consecutive interactions.
Accurate localization also benefits pose forecasting, as each pose is conditioned on its predicted interaction voxel.
On Cooking, which requires forecasting the longest interaction sequence ($K{=}10$), HIGFlow achieves slightly better pose accuracy, potentially benefiting from conditioning each pose on the full predicted location sequence, whereas \method~conditions each pose only on its own location. These results show that \method~transfers to continuous, ordered forecasting with limited changes and without relying on a language model.

\begin{figure*}[tb]
  \centering
  \includegraphics[width=\linewidth]{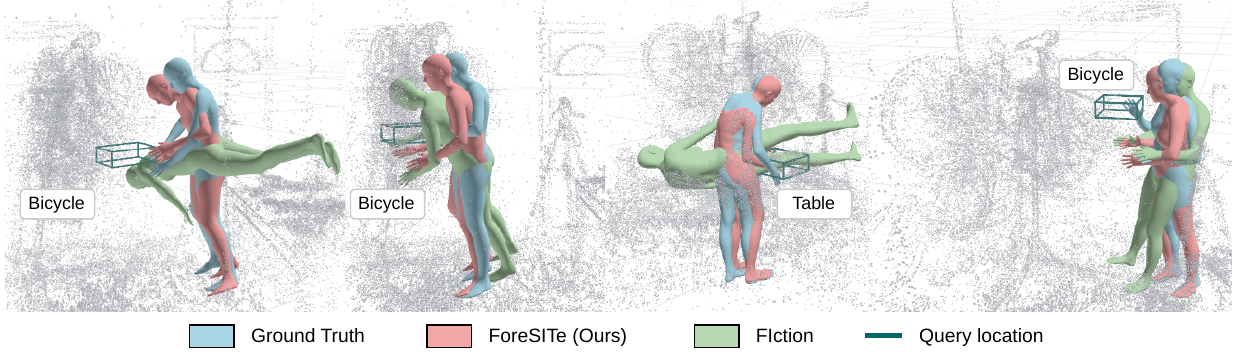}
    \caption{\textbf{Qualitative comparison of future interaction pose predictions.} Results on a test sample from the Bike Repair scenario.}
  \label{fig:bike-pose-1}
\end{figure*}

\begin{figure*}[tb]
  \centering
  \includegraphics[width=\linewidth]{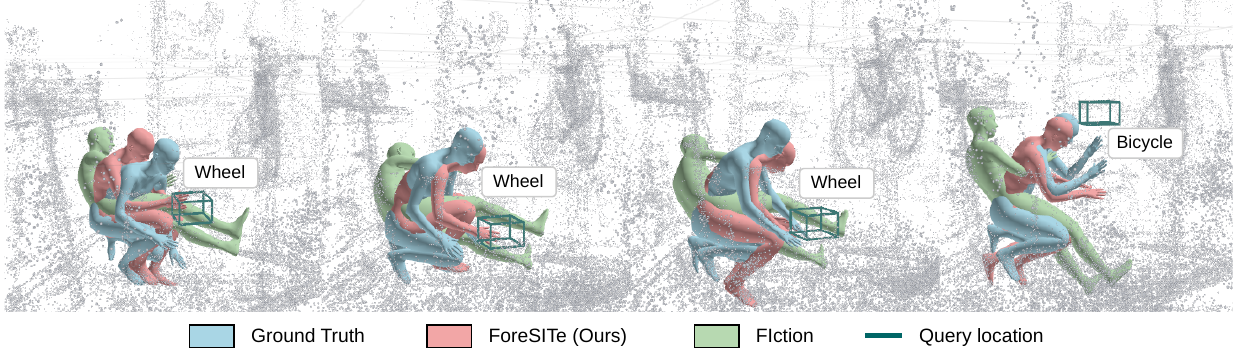}
    \caption{\textbf{Qualitative comparison of future interaction pose predictions.} Results on a test sample from the Bike Repair scenario, in which the body is working on a wheel in a challenging crouching pose. \method~can forecast meaningful interaction poses.}
  \label{fig:bike-pose-2}
\end{figure*}

\subsection{Computational Cost Analysis}
Table~\ref{tab:runtime} reports the inference cost per sample for predicting both the interaction map and $N_{\mathrm{s}}$ future poses. 
Since \fiction~\cite{Ashutosh_2025_CVPR} trains a separate model for each task, predicting both the interaction map and the pose requires running two transformers, each attending over all $16^3$ scene voxels, whereas \method~predicts both in a single model that encodes only the occupied voxels.
The cost of \fiction{} is nearly constant in $N_{\mathrm{s}}$, since sampling from its CVAE decoder adds negligible computation.
The cost of \method~is instead dominated by diffusion sampling and grows with the number of pose samples.

\begin{figure*}[tb]
  \centering
  \includegraphics[width=\linewidth]{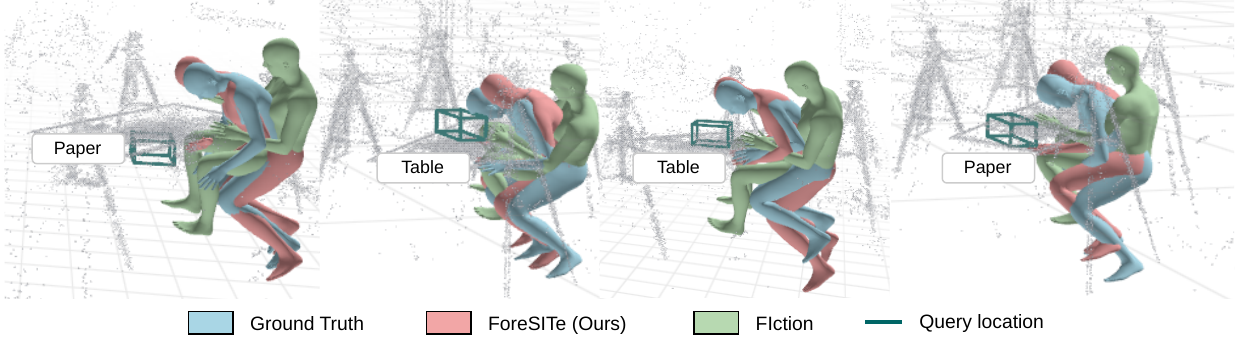}
    \caption{\textbf{Qualitative comparison of future interaction pose predictions.} Results on a test sample from the Health scenario.}
  \label{fig:bike-health-1}
\end{figure*}


\begin{figure*}[tb]
  \centering
  \includegraphics[width=\linewidth]{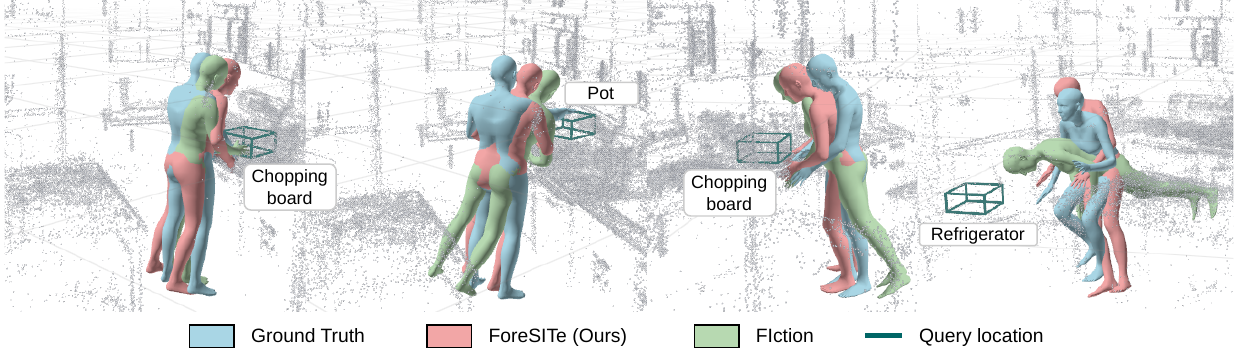}
    \caption{\textbf{Qualitative comparison of future interaction pose predictions.} Results on a test sample from the Cooking scenario.}
  \label{fig:pose-cooking-2}
\end{figure*}

\begin{figure*}[tb]
  \centering
  \begin{minipage}[t]{0.49\linewidth}
    \centering
    \includegraphics[width=\linewidth]{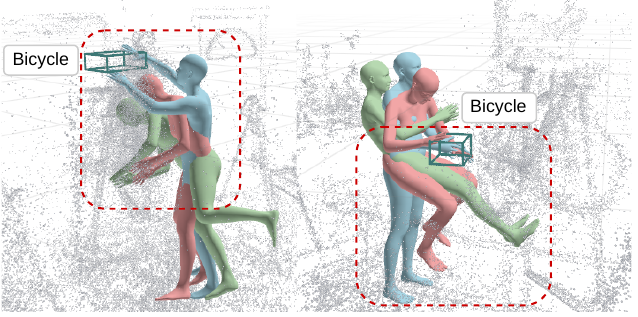}
    \vspace{1mm}
    {\small{(a)}}
  \end{minipage}\hfill
  \begin{minipage}[t]{0.49\linewidth}
    \centering
    \includegraphics[width=\linewidth]{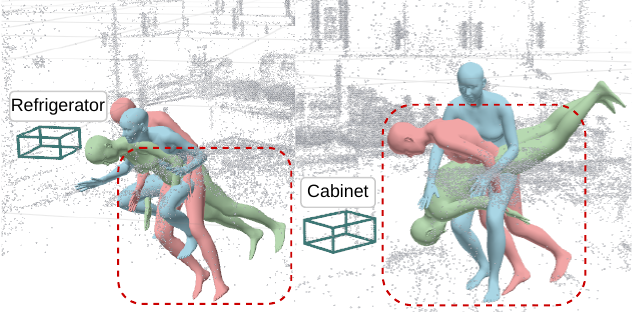}
    \vspace{1mm}
    {\small{(b)}}
  \end{minipage}
  \caption{\textbf{Qualitative comparison of future interaction pose predictions.} Representative failure cases on test sequences from the Bike Repair (left) and Cooking (right) scenarios.}
  \label{fig:pose-failure}
\end{figure*}


\begin{figure*}[tb]
  \centering
  \includegraphics[width=\linewidth]{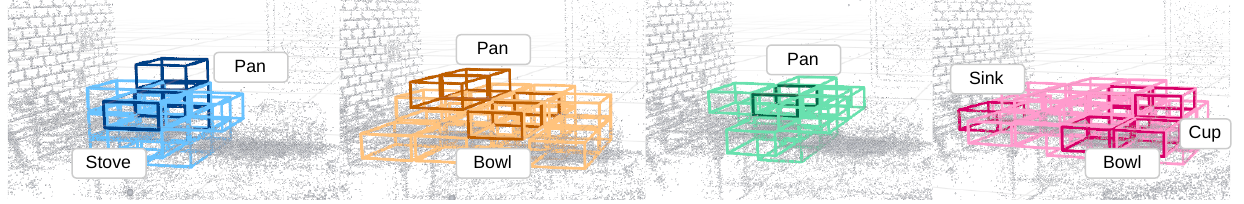}
    \caption{\textbf{Qualitative comparison of future interaction location predictions.} Results on a test sample from the Cooking scenario. Labels indicate the objects involved in ground-truth interactions. Darker voxels represent ground-truth interaction locations, while lighter voxels indicate predictions.}
  \label{fig:loc-cooking-2}
\end{figure*}

\begin{figure*}[tb]
  \centering
  \includegraphics[width=\linewidth]{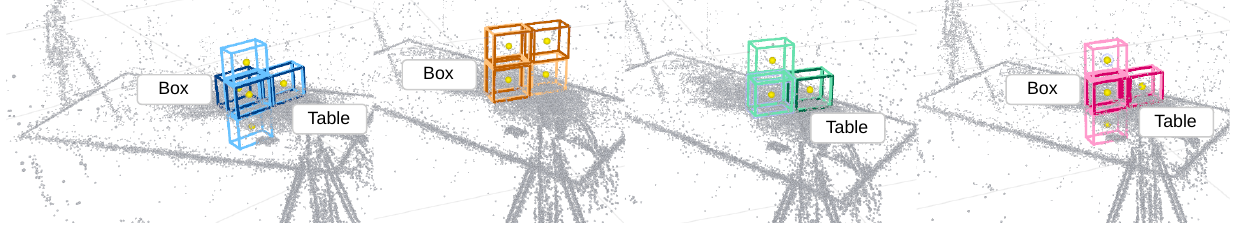}
    \caption{\textbf{Qualitative comparison of future interaction location predictions.} Results on a test sample from the Health scenario. Labels indicate the objects involved in ground-truth interactions. Darker voxels represent ground-truth interaction locations, while lighter voxels indicate predictions.}
  \label{fig:loc-health-1}
\end{figure*}

\begin{figure*}[tb]
  \centering
  \includegraphics[width=\linewidth]{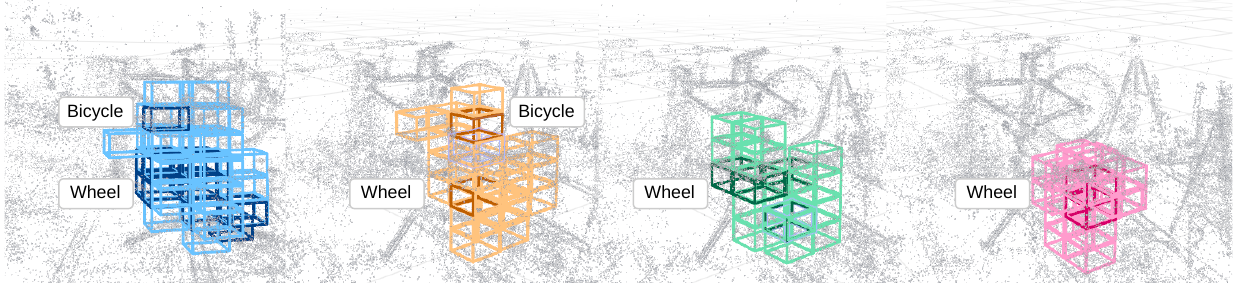}
    \caption{\textbf{Qualitative comparison of future interaction location predictions.} Results on a test sample from the Bike Repair scenario. Labels indicate the objects involved in ground-truth interactions. Darker voxels represent ground-truth interaction locations, while lighter voxels indicate predictions.}
  \label{fig:loc-bike-1}
\end{figure*}

\begin{figure*}[tb]
  \centering
  \includegraphics[width=\linewidth]{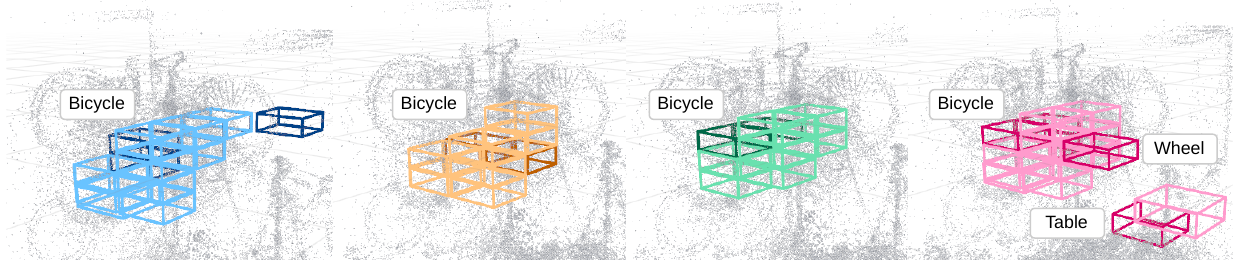}
    \caption{\textbf{Qualitative comparison of future interaction location predictions.} Results on a test sample from the Bike Repair scenario.
    \method~successfully predicts the interaction with the table in the last future time bin, correctly forecasting that it only occurs towards the end of the prediction horizon.
    Labels indicate the objects involved in ground-truth interactions. Darker voxels represent ground-truth interaction locations, while lighter voxels indicate predictions.}
  \label{fig:loc-bike-2}
\end{figure*}

\subsection{Additional Qualitative Results}
Figures from~\ref{fig:bike-pose-1} to~\ref{fig:pose-cooking-2} provide further qualitative comparisons of future interaction pose prediction on test sequences of the three scenarios.
\method~produces high-quality interaction poses, improving over previous methods.
For Bike Repair, we also include a particularly challenging sequence, shown in Figure~\ref{fig:bike-pose-2}, in which the actor works on a wheel while crouching. 
Despite the difficulty of this pose, \method~successfully forecasts plausible interaction poses. 
Still, poses that deviate strongly from standing upright are among the hardest cases for interaction pose forecasting. In Figure~\ref{fig:pose-failure} we show failure cases from the Bike Repair and Cooking scenarios and we can see that our method struggles with challenging reaching poses, like reaching overhead or to lower locations.
Figures from~\ref{fig:loc-cooking-2} to~\ref{fig:loc-bike-2} provide further qualitative examples for future interaction location prediction.
Darker voxel colors represent ground truth locations, while lighter colors represent predictions. Despite the inherent multi-modality of future interaction prediction, where multiple objects may plausibly be interacted with following the same observation, \method~consistently identifies semantically meaningful interaction regions.

\end{document}